\documentclass[a4paper,10pt,twoside,twocolumn]{article}
\usepackage[a4paper,inner=20mm,outer=20mm,top=26mm,bottom=23mm,columnsep=8mm]{geometry}
\usepackage[numbers,sort&compress]{natbib}
\usepackage[utf8]{inputenc}
\usepackage[T1]{fontenc}
\usepackage{newunicodechar}
\newunicodechar{≥}{\ensuremath{\geq}}
\DeclareUnicodeCharacter{202F}{\,}
\usepackage{graphicx}
\usepackage{array}
\usepackage{multirow}
\usepackage{booktabs}
\usepackage{tabularray}
\UseTblrLibrary{booktabs,varwidth}
\usepackage{amsmath}
\usepackage{amssymb}
\usepackage{enumitem}
\usepackage{placeins}
\usepackage{textcomp}
\usepackage{textgreek}
\usepackage{float}
\PassOptionsToPackage{hyphens}{url}
\usepackage{url} \usepackage{xurl}
\usepackage{xcolor}
\usepackage{subcaption}
\usepackage{ragged2e}
\usepackage[figuresright]{rotating}
\usepackage{pgfplots}\pgfplotsset{compat=1.18}
\usepackage{stfloats}

\usepackage{adjustbox}
\usepackage{titlesec}
\usepackage{fancyhdr}
\usepackage[colorlinks=true,citecolor=blue!65!black,linkcolor=red!65!black,urlcolor=blue!65!black]{hyperref}
\titleformat{\section}{\normalfont\large\bfseries}{\thesection}{1em}{}
\titleformat{\subsection}{\normalfont\normalsize\bfseries}{\thesubsection}{1em}{}
\titleformat{\subsubsection}{\normalfont\normalsize\bfseries}{\thesubsubsection}{1em}{}
\titlespacing*{\section}{0pt}{12pt plus 3pt minus 2pt}{6pt}
\titlespacing*{\subsection}{0pt}{10pt plus 2pt minus 2pt}{4pt}
\hypersetup{pdftitle={Deep Learning-Based Quantification of Visible Glass Beads in Pavement Markings},pdfauthor={Muhammad Fahad Ali, Babak Asadi, Ramez Hajj}}
\newcommand{\doi}[1]{\url{https://doi.org/#1}}
\begin{document}
\twocolumn[
\begin{@twocolumnfalse}
\begin{center}
{\Large\bfseries Deep Learning-Based Quantification of Visible Glass Beads in Pavement Markings\par}
\vspace{15pt}
{\large Muhammad Fahad Ali, Babak Asadi, Ramez Hajj\par}
\vspace{5pt}
University of Illinois Urbana-Champaign\par
\vspace{3pt}
{\small\texttt{\{mali19,basadi2,rhajj\}@illinois.edu}\par}
\end{center}
\vspace{10pt}
\end{@twocolumnfalse}
]
\thispagestyle{empty}
\noindent{\small\textbf{Abstract.} Retroreflectivity is the primary performance measure used to assess the nighttime visibility of pavement markings. Although glass beads provide retroreflectivity, conventional retroreflectivity measurements do not directly quantify bead coverage or distribution. Direct bead quantification can help identify application deficiencies in newly installed markings and provide a low-cost means of monitoring bead loss during service, particularly for agencies with limited access to retroreflectometers. This study develops and evaluates a deep learning-based method for quantifying visible glass bead coverage, count, and spatial distribution using close-range smartphone images. A dataset comprising 1,181 image patches (512 × 512 pixels) with 26,814 manually annotated beads was developed from roadway markings, airfield markings, and laboratory specimens. Data partitioning was performed at the parent-image level to prevent data leakage. Six conventional image analysis methods and 21 encoder–decoder configurations were evaluated alongside different loss functions and instance segmentation models. Deep learning substantially outperformed conventional methods, while segmentation accuracy varied little among encoder–decoder configurations. U-Net with an EfficientNet-B4 encoder achieved a Dice coefficient of 0.884. Watershed-based separation of touching beads reduced the mean absolute counting error from 2.85 to 1.68 beads per patch, approaching that of the larger Mask2Former model (1.59). Field application at seven Minnesota sites revealed nonuniform transverse bead coverage, with five sites exhibiting lower coverage near marking edges. Laboratory measurements showed progressive reductions in bead coverage over 3,000 cycles of pneumatic tire loading. Offline desktop and Android applications were developed to support construction quality assessment and condition monitoring of pavement markings.\par}
\vspace{7pt}
\noindent{\small\raggedright\textbf{Keywords:} Pavement marking \enspace\textperiodcentered\enspace Glass bead \enspace\textperiodcentered\enspace Semantic segmentation \enspace\textperiodcentered\enspace Deep learning \enspace\textperiodcentered\enspace Computer vision \enspace\textperiodcentered\enspace Condition assessment\par}

\section{Introduction}

Retroreflective pavement markings are critical traffic control devices which improve nighttime visibility by returning headlight illumination toward the driver. This retroreflective response is primarily produced by glass beads that are dropped onto or premixed into the marking material during construction. The optical performance of the beads depends on their size, refractive index, surface cleanliness, and embedment depth in the binder \cite{zhang2010impact,mazzoni2024field}. Because glass beads are central to retroreflective performance, their retention and distribution matter for initial marking quality, service life, and maintenance decisions.

In practice, marking condition is evaluated through visual inspection by trained assessors and through retroreflectivity measurement with portable or vehicle-mounted retroreflectometers with standardized geometry \cite{astm_e1710}. Visual inspection identifies obvious wear, and retroreflectivity readings support acceptance and compliance with minimum maintained retroreflectivity requirements \cite{fhwa2022minimum}. Neither method, however, directly quantifies the glass beads responsible for the nighttime visibility of pavement markings. A retroreflectivity reading summarizes the combined optical response of the marking within the instrument footprint. Low readings therefore do not indicate whether the cause is inadequate bead coverage, nonuniform bead distribution, binder wear, contamination, or a combination of these. Visual inspection, likewise, provides no consistent quantitative record of bead presence and its variation across the marking surface. Furthermore, the costs associated with acquiring retroreflectometers and conducting routine measurements can pose significant financial and operational challenges for smaller transportation agencies \cite{fhwa2022minimum}. 

These limitations are particularly important for newly applied markings, as bead application strongly influences initial retroreflectivity and subsequent performance. For longitudinal markings, the focus of this study, drop-on beads must be applied at the specified rate and distributed uniformly across the marking width while the binder remains wet \cite{VDOTCCWA2021PavementMarkingManual,FDOT2023FM5541,NYSDOT2024CIM640,txdotPavementMarkingHandbook}. Sparse or uneven application can reduce initial retroreflectivity and contribute to premature performance loss \cite{VDOTCCWA2021PavementMarkingManual,FDOT2023FM5541,NYSDOT2024CIM640,zhao2023prediction}.
Conventional bead gun calibration procedures verify the quantity of
beads discharged at a predetermined striping speed but do not directly
measure the quantity or distribution of beads deposited on the marking
surface \cite{idot2015pavementmarking}.
Even when the specified application rate is maintained, factors such
as wind speed, variations in striping vehicle speed, bead gun alignment,
and binder properties can affect bead deposition, distribution, and
embedment \cite{txdotPavementMarkingHandbook,tsai2015developing}.
Furthermore, a portion of the discharged beads may be deposited outside
the marking boundaries or fail to embed in the binder
\cite{boulanger2014screening,fhwa2013demonstration}.
Consequently, compliance with the specified bead application rate does
not necessarily ensure adequate or uniform bead coverage.
Verification of bead distribution during construction relies largely
on visual inspection \cite{idot2015pavementmarking,
txdotPavementMarkingHandbook}, while conventional retroreflectivity
measurements based on spatial sampling may not capture localized
deficiencies in bead coverage \cite{astm2022d7585}.
Direct quantification of glass bead coverage and distribution could
complement existing measures of application quality, while repeated measurements at the same locations could support
condition monitoring through the quantification of bead loss during
service.

The same need for direct bead measurement also applies to airfield markings. In the United States, these markings are reflectorized with drop-on beads based on Federal Aviation Administration (FAA) specifications \cite{faa_ac_marking} and are inspected as part of the self-inspection requirements of Title 14 of the Code of Federal Regulations (CFR), Part~139 \cite{cfr139}. Standard retroreflectometer geometry, however, is designed to represent the viewing conditions of a roadway driver and does not capture the range of viewing and illumination geometries encountered on airfields \cite{astm_e1710}. A direct measure of visible bead coverage could complement retroreflectivity measurements by providing information about the physical bead condition independent of a single standardized observation geometry.

Across both highway and airfield applications, close-range photographs provide a practical means of measuring visible bead coverage and spatial distribution. Automatic bead extraction from field images is challenging, however. Beads appear as small, approximately circular objects, and partial embedment can distort their visible shape. Many have low contrast relative to the surrounding binder and aggregate. Image appearance also varies substantially across sites because of differences in background color, surface texture, illumination, wear, contamination, and exposed aggregate \cite{zhang2010impact,kang2025computer}.

Given these challenges, previous studies have explored image-based methods for measuring glass beads. Zhang et al. photographed worn in-service highway markings and tested global thresholding, region growing, and watershed segmentation. These automated methods could not reliably distinguish beads from the surrounding binder, exposed substrate, and worn regions, so the authors ultimately used a semi-automated method that required a manual click on each bead \cite{zhang2010impact}. More recently, a computer-vision system was developed to detect applied beads and classify their refractive index using purpose-built imaging equipment for construction quality inspection \cite{kang2025computer}. These studies demonstrate the feasibility of image-based bead measurement but also highlight the limitations of fixed image-processing rules and the dependence of some systems on controlled imaging conditions.

Artificial intelligence (AI) has been applied across pavement engineering, including the characterization and performance prediction of asphalt materials \cite{moussa2021modeling,deng2024physics,asadi2025hybrid}, automated detection and segmentation of pavement distresses \cite{maeda2018road,zou2019deepcrack,asadi2026fms, asadi2026controllable}, and maintenance and rehabilitation decision-making through reinforcement learning \cite{yao2020deep,han2021asphalt,yao2024multiagent}. Within this broader context, deep learning-based semantic segmentation offers an alternative for visible bead assessment by learning bead appearance from annotated examples rather than relying on predefined color, contrast, or shape rules. Encoder-decoder architectures such as U-Net \cite{ronneberger2015unetconvolutionalnetworksbiomedical} have demonstrated strong performance in related pavement image-analysis tasks \cite{kong2022automatic,dong2023intelligent}. However, the ability of these models to segment beads in ordinary images of weathered field markings remains largely unexplored. To the authors' knowledge, deep learning has not been evaluated for bead-level segmentation in close-range images collected across multiple in-service pavement marking sites. Most computer-vision research on pavement markings has instead focused on detecting and classifying markings at the roadway scale rather than assessing individual beads.

The objective of this work is to develop and evaluate an image-based workflow that converts close-range marking photographs into bead-presence masks, bead counts, and bead coverage. The study scope includes: (1) developing a multi-site dataset of 1{,}181 annotated patches containing 26{,}814 hand-labeled beads, split at the parent-image level to prevent leakage; (2) comparing six classical image-processing baselines against learned segmentation to test whether fixed rules are sufficient for this task; (3) evaluating the sensitivity of bead-segmentation performance to encoder-decoder architecture and training loss; and (4) evaluating the selected model across field sites and illustrating its application to in-service markings and laboratory wear specimens. The evaluation quantifies segmentation and counting performance on parent-image-separated evaluation imagery, while construction acceptance, longitudinal monitoring, and airfield inspection are presented as potential applications.%

\section{Dataset and Site Characterization}

\subsection{Site Descriptions}

\begin{figure*}[!tbp]
\centering
\includegraphics[width=0.9\linewidth]{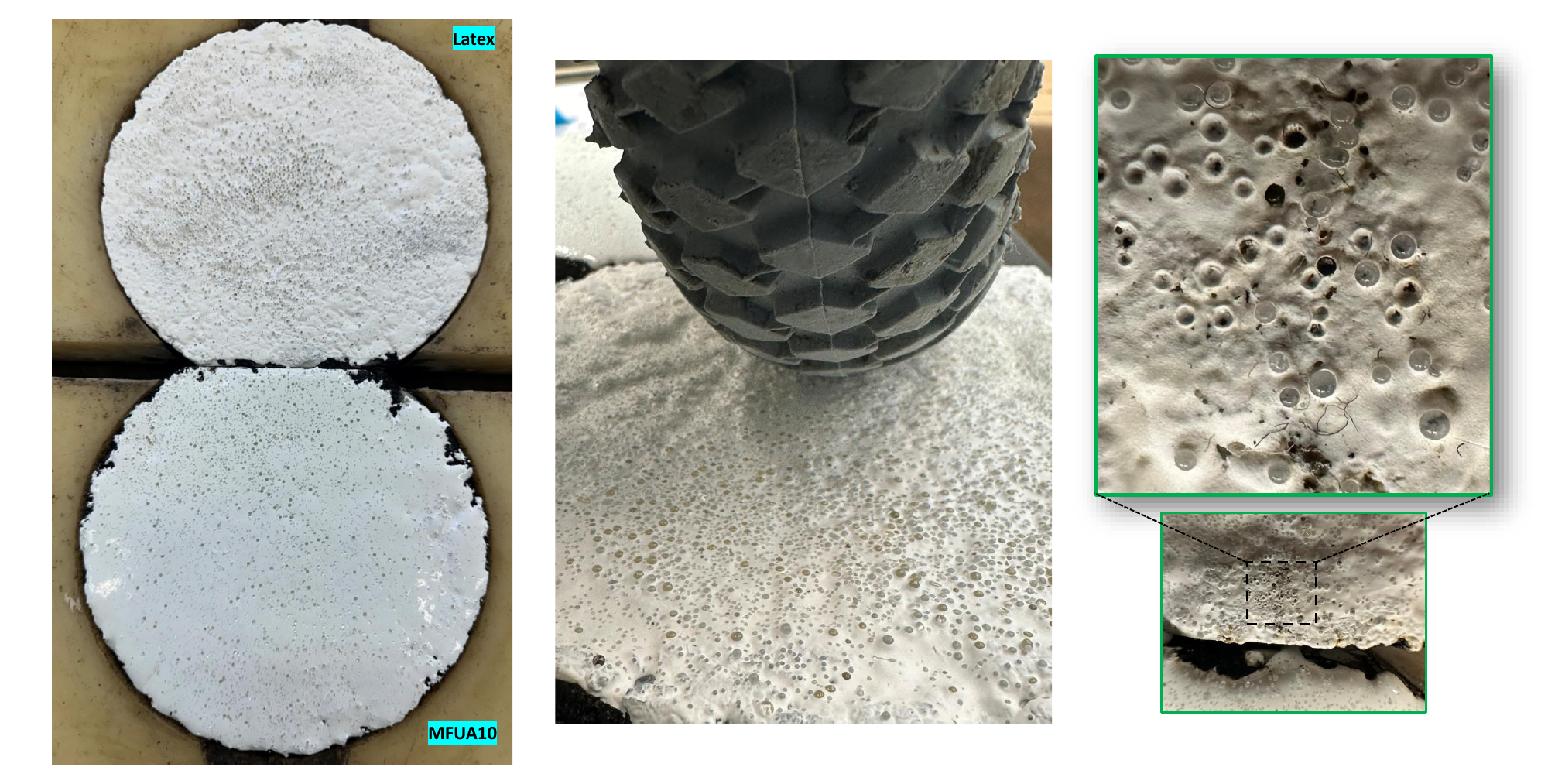}
\caption{Laboratory pavement marking specimens, simulated tire-wear conditioning, and a close-range worn surface showing visible beads and bead sockets.}
\label{fig:hwtt_prep}
\end{figure*}

Close-range images were collected at seven sites using an iPhone camera held approximately 2.5~cm above the marking surface. This close-range imaging was required to resolve individual beads, surface-level wear, and the texture of the surrounding marking material, which are not captured at sufficient resolution from typical inspection distances. Six sites were field markings: five fairly worn markings on low-traffic roads in Urbana-Champaign, Illinois, United States, and one in-service runway marking at the University of Illinois Willard Airport (CMI). The seventh site consists of laboratory asphalt specimens prepared to fit Hamburg Wheel Tracking Test (HWTT) molds. A two-component modified functional urethane acrylic (MFUA) traffic marking material and drop-on glass beads were applied to the specimens' surfaces, which were then subjected to controlled pneumatic tire loading (rather than a conventional HWTT steel wheel) to produce progressive surface wear at laboratory scale. Figure~\ref{fig:hwtt_prep} illustrates the laboratory specimens and wear-conditioning process using the HWTT.

Throughout this paper, the field sites are identified as F1 through F6, where F1 is the airfield runway, and the laboratory site is identified as Lab. In total, the dataset contains 1{,}181 paired image--annotation patches and 26{,}814 annotated bead instances. Per-site counts and split assignments are reported in Table~\ref{tab:splits}.

\begin{figure*}[!tbp]
\centering
\includegraphics[width=0.9\linewidth]{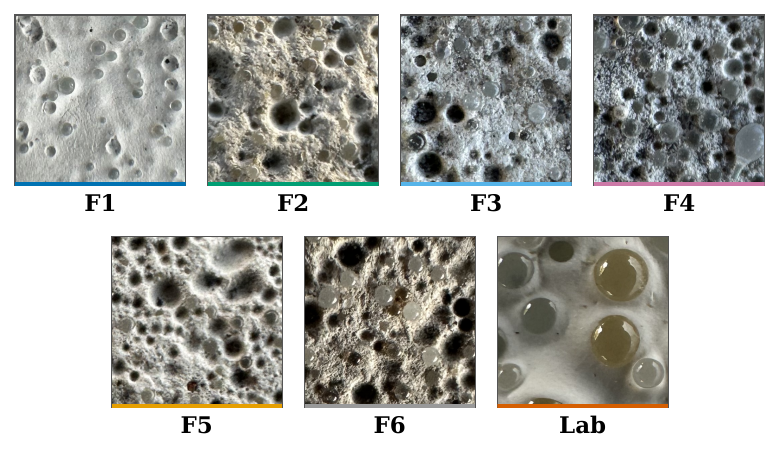}
\caption{One patch from each site, selected as the patch whose bead count is closest to the site's median. The colored stripe at the bottom of each panel identifies the site and matches the color used in Figure~\ref{fig:metric_distributions}.}
\label{fig:dataset_overview}
\end{figure*}

Figure~\ref{fig:dataset_overview} shows one patch from each site, selected as the patch whose bead count is closest to that site's median. Visual differences are evident across the sites. F1 shows beads on a relatively uniform light background. F2-F6 show darker, more textured, weathered surfaces with mixed bead retention. The Lab patch shows beads against the more uniform background of a laboratory-applied marking at its initial stage. The colored stripe at the bottom of each panel identifies the site and matches the line color used for the same site in Figure~\ref{fig:metric_distributions}.

\subsection{Site-Level Dataset Statistics}

\begin{figure*}[!tbp]
\centering
\includegraphics[width=0.9\linewidth]{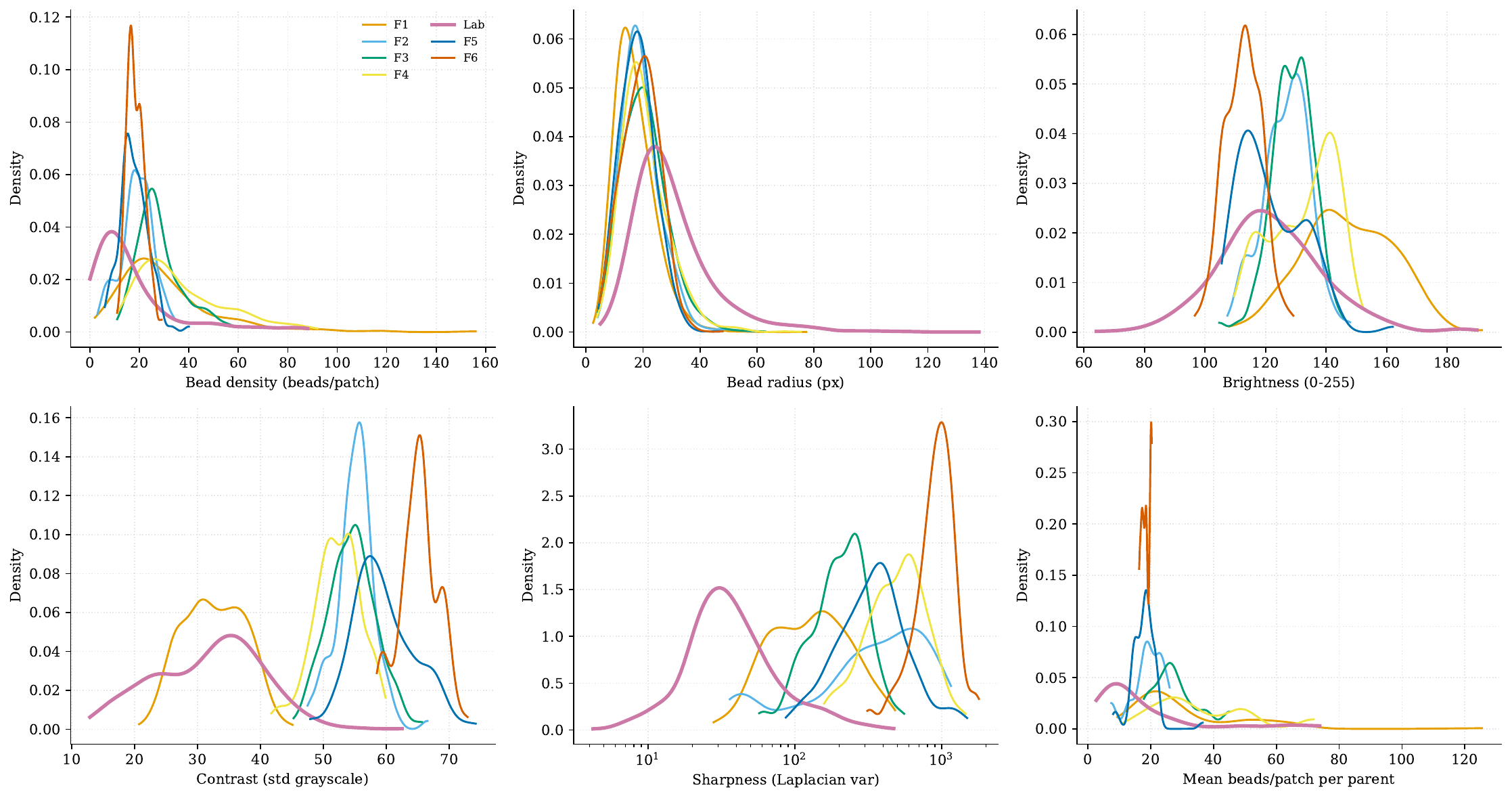}
\caption{Per-site distributions of six dataset descriptors computed at the bead, patch, or parent-image level. Each panel overlays kernel density estimates for the seven sites. Laplacian variance is shown on a logarithmic axis because the Lab site has substantially lower values than the field sites. The Lab curve is drawn with increased line width for visibility. Site colors are consistent with Figure~\ref{fig:dataset_overview}.}
\label{fig:metric_distributions}
\end{figure*}

To characterize variation among the sites, six image- and annotation-derived descriptors were computed at the bead, patch, or parent-image level and summarized by site. All descriptors operate on the raw $512\times512$ red, green, and blue (RGB) image patch~$I$ or its grayscale equivalent~$I_g$. The descriptors and their definitions are given in Table~\ref{tab:metric_defs}, and per-site distributions are shown in Figure~\ref{fig:metric_distributions}.

\begin{table*}[!tbp]
\caption{Dataset split by site, reported as parent images/patches. An approximately 70/15/15 parent-level ratio was targeted for each field site. The laboratory training set is limited to approximately 200 patches so that field and laboratory data are more balanced during training; the laboratory validation and evaluation sets use the full available data.}
\label{tab:splits}
\centering
\small
\setlength{\tabcolsep}{6pt}
\begin{adjustbox}{max width=\linewidth}
\begin{tabular}{lrrrr}
\toprule
\textbf{Site} & \textbf{Train (P/N)} & \textbf{Val (P/N)} & \textbf{Evaluation (P/N)} & \textbf{Total (P/N)} \\
\midrule
F1   & 18 / 160 &  4 /  35 &  4 /  29 &  26 /  224 \\
F2   &  7 /  70 &  2 /  11 &  2 /  20 &  11 /  101 \\
F3   &  6 /  61 &  2 /  20 &  2 /  20 &  10 /  101 \\
F4   &  7 /  62 &  2 /  11 &  2 /  13 &  11 /   86 \\
F5   &  9 /  77 &  2 /  14 &  2 /  19 &  13 /  110 \\
F6   &  6 /  57 &  2 /  14 &  2 /  12 &  10 /   83 \\
Lab  & 23 / 204 & 20 / 150 & 20 / 122 &  63 /  476 \\
\midrule
\textbf{Total} & \textbf{76 / 691} & \textbf{34 / 255} & \textbf{34 / 235} & \textbf{144 / 1{,}181} \\
\bottomrule
\end{tabular}
\end{adjustbox}
\par\smallskip
\footnotesize{P = parent images; N = patches.}
\end{table*}

\begin{table*}[!tbp]
\caption{Definitions of the six descriptors used to characterize the dataset at the bead, patch, and parent-image levels. $I_g$ denotes the grayscale patch; $H \times W = 512 \times 512$ is the patch size; $B(p)$ is the set of bead annotations in patch~$p$; and $P_q$ is the set of patches from parent image~$q$.}
\label{tab:metric_defs}
\centering
\small
\setlength{\tabcolsep}{6pt}
\renewcommand{\arraystretch}{1.4}
\begin{adjustbox}{max width=\linewidth}
\begin{tabular}{c p{0.15\linewidth} p{0.35\linewidth} p{0.38\linewidth}}
\toprule
\textbf{\#} & \textbf{Descriptor} & \textbf{Definition} & \textbf{Notes} \\
\midrule
1 & Bead count &
$n_{\text{bead}}(p) = \big|\{b \in B(p)\}\big|$ &
Number of annotated beads in patch~$p$. Reported as the per-site mean. \\
2 & Bead radius &
$r(b) = \sqrt{(p_x-c_x)^2 + (p_y-c_y)^2}$ for circles; $r(b) = \sqrt{A(b)/\pi}$ for polygons &
Circle radius and polygon equivalent-area radius from area $A(b)$. Aggregated per site as the median across all bead instances, with $r_{10}$ and $r_{90}$ describing the spread. \\
3 & Brightness &
$\mu(p) = \dfrac{1}{HW}\sum\limits_{x,y} I_g(x,y)$ &
Mean grayscale intensity on a 0--255 scale. \\
4 & Contrast &
$\sigma(p) = \sqrt{\dfrac{1}{HW}\sum\limits_{x,y}\bigl(I_g(x,y)-\mu(p)\bigr)^2}$ &
Standard deviation of grayscale intensities within the patch. \\
5 & Laplacian variance &
$\mathrm{Lap}(p) = \mathrm{Var}\!\bigl(\nabla^2 I_g(x,y)\bigr)$ &
A no-reference indicator of image focus and high-frequency edge
content; also influenced by surface texture. Plotted on a logarithmic
axis in Figure~\ref{fig:metric_distributions}. \\
6 & Parent-mean count &
$\bar{n}_q = \dfrac{1}{|P_q|}\sum\limits_{p \in P_q} n_{\text{bead}}(p)$ &
Mean bead count across the patches $P_q$ of parent image~$q$. The
per-site distribution describes variation among parent images within
each site. \\
\bottomrule
\end{tabular}
\end{adjustbox}
\end{table*}

Figure~\ref{fig:metric_distributions} shows substantial variation in bead population, image appearance, and surface condition across the seven sites. Among the field sites, mean bead count ranges from about 18 beads per patch at F5 and F6 to 37 at F4, a more than two-fold difference. Brightness, contrast, and Laplacian variance also vary, reflecting differences in pavement background, illumination, surface texture, and weathering. The Lab site has larger annotated beads than the field sites (median radius near 27~px versus 16--20~px) and lower Laplacian variance, likely reflecting its smoother, more uniform background and lower high-frequency texture. Variation among parent images within each site is also present, and the next subsection describes how the split was performed at the parent-image level.

\subsection{Dataset Splits}

The patches were divided into training, validation, and evaluation sets at the parent-image level rather than at the patch level. Patches cropped from the same parent photograph are adjacent crops of the same physical surface and share lighting, texture, and bead population. Splitting these patches individually could place near-duplicate observations in both the training and evaluation sets and inflate evaluation performance. Accordingly, all patches from a given parent image were assigned to the same split. An approximately 70/15/15 parent-level ratio was targeted for each field site, with at least two parent images reserved for evaluation at every site.

The laboratory site was allocated differently because it contained substantially more patches than any individual field site. Allowing all available laboratory patches to enter the training set would have caused the laboratory imagery to dominate model training and bias it toward laboratory appearance. To balance the dataset, the number of laboratory parent images assigned to training was limited to produce approximately 200 training patches, while all patches from the laboratory parents assigned to validation and evaluation were retained. The final dataset contained 691 training patches, 255 validation patches, and 235 evaluation patches, with no parent image shared among the splits (Table~\ref{tab:splits}).

\section{Image-Based Bead Presence Assessment Workflow}
\label{sec:workflow}

The developed workflow converts close-range pavement marking images into bead-presence maps and summary quantities. The task is binary semantic segmentation of visible retroreflective glass beads. This section describes ground-truth mask preparation, reference image-analysis baselines, architecture screening and training, inference, watershed-based counting for the selected model, and model behavior diagnostics.

\subsection{Problem Formulation}
\label{sec:problem_formulation}

Each input is a $512 \times 512$ RGB patch, $I \in \mathbb{R}^{H \times W \times 3}$ with $H = W = 512$. The target is a binary ground-truth mask $G \in \{0,1\}^{H \times W}$, in which bead pixels are one and all other pixels are zero. A segmentation model $f_{\theta}$ produces a bead-presence probability map,
\begin{equation}
  \hat{Y} = f_{\theta}(I), \qquad \hat{Y}(x,y) \in [0,1],
  \label{eq:probability_map}
\end{equation}
which is thresholded at an operating threshold $\tau$ to obtain the predicted binary mask $M_{\tau}$:
\begin{equation}
  M_{\tau}(x,y) =
  \begin{cases}
    1, & \hat{Y}(x,y) \geq \tau, \\
    0, & \hat{Y}(x,y) < \tau .
  \end{cases}
  \label{eq:threshold}
\end{equation}
The scope was limited to visible bead presence. Bead sockets, embedment state, binder damage, and retroreflectivity were not captured.

\subsection{Ground-Truth Mask Preparation}
\label{sec:mask_generation}

Each visible bead was manually delineated in LabelMe as a circle (a center and a boundary point) or a polygon. The ground-truth mask $G$ is the union of all filled shapes rasterized into a binary image. Overlapping shapes merge in this mask, so it is used for pixel-level training and evaluation, while the original annotation objects are retained as individual bead instances for count-level evaluation.

\subsection{Reference Image Analysis Baselines}
\label{sec:baselines}

Six baselines were evaluated on the same parent-level split and the same LabelMe-derived ground truth as the deep-learning models. Parameters were selected on the validation set by mean Dice, and each baseline was then evaluated on the fixed evaluation set. For count-based evaluation, predicted masks were processed with 8-connectivity and a 50-pixel minimum component area, the same speckle-removal rule used on the deep-model outputs (Section~\ref{sec:inference_outputs}); pixel-level metrics used the unfiltered binary masks. Baseline and deep-model counts are both reported on this connected-components basis. A distance-transform watershed step was then used to split touching beads before counting, but only as post-processing on the model prediction (Section~\ref{sec:methods_watershed}); it is distinct from the Otsu-based watershed segmentation baseline in Table~\ref{tab:reference_baselines_methods} and does not affect the baseline comparison. The baselines are summarized in Table~\ref{tab:reference_baselines_methods}, with full decision rules and validation selected settings in Tables~\ref{tab:baselines_rules} and~\ref{tab:baselines_params}. The evaluated methods include thresholding in the CIELAB
and hue, saturation, and value (HSV) color spaces,
Laplacian-of-Gaussian (LoG) blob detection, and other
conventional image analysis techniques.

\begin{table*}[!tbp]
\centering
\caption{Reference image-analysis baselines evaluated for visible bead segmentation. Full decision rules and validation selected settings are given in Tables~\ref{tab:baselines_rules} and~\ref{tab:baselines_params}.}
\label{tab:reference_baselines_methods}
\small
\setlength{\tabcolsep}{5pt}
\renewcommand{\arraystretch}{1.25}
\begin{adjustbox}{max width=\linewidth}
\begin{tabular}{p{0.25\linewidth} p{0.39\linewidth} p{0.29\linewidth}}
\toprule
\textbf{Baseline} & \textbf{Operating principle} & \textbf{Hypothesis tested} \\
\midrule
Otsu thresholding &
Global brightness threshold on the grayscale patch. &
Beads are separable by global brightness. \\
Adaptive thresholding &
Local Gaussian thresholding against a windowed mean. &
Local illumination correction improves bead detection. \\
Color thresholding &
Percentile cutoffs in CIELAB lightness with hue, saturation, and value (HSV) saturation gating. &
Beads are better isolated in perceptual brightness and color channels. \\
Laplacian-of-Gaussian (LoG) blob detection &
Scale-space Laplacian-of-Gaussian detection of bright circular blobs. &
Beads behave as bright, approximately circular objects. \\
Watershed segmentation &
Otsu foreground followed by distance-transform watershed. &
Morphology can separate touching bead-like regions. \\
Random Forest &
Per-pixel classification on 17 handcrafted color, texture, and edge
features. &
Non-deep handcrafted features are sufficient. \\
\bottomrule
\end{tabular}
\end{adjustbox}
\end{table*}

\subsubsection{Reference Baseline Details}
\label{app:baselines}

This section documents the decision rules and validation settings of the six reference baselines summarized above. Table~\ref{tab:baselines_rules} gives the decision rule or feature set for each baseline. Table~\ref{tab:baselines_params} reports the parameter grids evaluated on the validation set and the final parameter values.

\begin{table*}[!tbp]
\centering
\caption{Decision rules and features of the reference image analysis baselines.}
\label{tab:baselines_rules}
\scriptsize
\SetTblrInner{rowsep=3pt,colsep=3pt}
\begin{tblr}{
    width=\textwidth,
    colspec={
        Q[l,wd=0.18\textwidth]
        Q[l,wd=0.26\textwidth]
        X[l]
    },
    row{1}={font=\bfseries},
    hline{1,2,Z}={0.6pt},
}
Baseline & Core operation & Decision rule or features \\

Otsu thresholding &
Global thresholding on the grayscale patch. &
A single threshold $t_{\mathrm{Otsu}}$ is selected by maximizing
between class variance. The decision rule is
$M(x,y)=\mathbb{I}\{I_g(x,y)>t_{\mathrm{Otsu}}\}$.
\\

Adaptive thresholding &
Local Gaussian thresholding on the grayscale patch. &
Each pixel is compared with a local weighted mean using
$M(x,y)=\mathbb{I}\{I_g(x,y)>\mu_{\mathcal{N}}(x,y)-C\}$.
Here, $\mu_{\mathcal{N}}$ is computed over a local window. \\

Color thresholding &
Thresholding in CIELAB and HSV color spaces. &
Pixels are selected using an upper percentile cutoff on Lab lightness
and optional saturation gating. The decision rule is
$M(x,y)=\mathbb{I}\{L^*(x,y)\geq P_q(L^*)\}
\mathbb{I}\{S(x,y)\leq S_{\max}\}$.
\\

LoG blob detection &
Scale space Laplacian of Gaussian detection. &
Blob candidates are detected from extrema of the normalized LoG
response, where
$R(x,y,\sigma)=\sigma^2\nabla^2(G_{\sigma}*I_g)$.
Detected blobs are rasterized as circular regions using the detected
scale. \\

Watershed segmentation &
Otsu foreground extraction followed by distance transform watershed. &
A foreground mask is cleaned morphologically, converted to a distance
map $D$, and separated using
$\mathrm{labels}=\mathrm{watershed}(-D,\mathrm{markers})$.
\\

Random Forest &
Per pixel classification using manually defined features. &
Each pixel is represented by a 17 dimensional feature vector containing
color, brightness, local texture, and edge information. The vector is
$\mathbf{z}(x,y)=[\mathbf{c}_{RGB},\mathbf{c}_{Lab},
\mathbf{c}_{HSV},I_g,\mu,\sigma,\mathbf{e}]$, where $\mu$ and
$\sigma$ are local means and standard deviations at two
window scales. The term
$\mathbf{e}=\{|\nabla I_g|,\nabla^2 I_g,\mathrm{DoG}\}$ contains edge
and blob response features. A Random Forest classifies each pixel as
bead or background. \\

\end{tblr}
\end{table*}

\begin{table*}[!tbp]
\centering
\caption{Parameter grids and selected values for the reference baselines. Parameters were selected by maximizing mean validation Dice.}
\label{tab:baselines_params}
\small
\setlength{\tabcolsep}{5pt}
\renewcommand{\arraystretch}{1.25}
\begin{adjustbox}{max width=\linewidth}
\begin{tabular}{p{0.25\linewidth} p{0.39\linewidth} p{0.29\linewidth}}
\toprule
\textbf{Baseline} & \textbf{Grid evaluated on validation} &
\textbf{Selected value}
\tabularnewline
\midrule
Otsu thresholding &
None. &
Not applicable
\tabularnewline
Adaptive thresholding &
Block size $\in \{15,25,35,51\}$ and offset
$C \in \{-5,-2,0,2,5\}$. &
Block size $=15$ and $C=5$
\tabularnewline
Color thresholding &
Lightness percentile $q \in \{90,92,95,97,99\}$ and
$S_{\max} \in \{60,100,255\}$. &
$q=90$ and $S_{\max}=100$
\tabularnewline
LoG blob detection &
$\sigma_{\min} \in \{1.0,1.5\}$,
$\sigma_{\max} \in \{4.0,6.0,8.0\}$, six scales, and response
threshold $\in \{0.02,0.04,0.08\}$. &
$\sigma_{\min}=1.5$, $\sigma_{\max}=8.0$, and threshold $=0.02$
\tabularnewline
Watershed segmentation &
Opening kernel size $\in \{1,3,5\}$ and peak threshold
$p \in \{0.3,0.4,0.5,0.6\}$ as a fraction of $D_{\max}$. &
Kernel $=1$ and $p=0.3$
\tabularnewline
Random Forest &
200 trees, maximum depth 15, minimum leaf size 20, balanced class
weights, and 4{,}000 pixels per patch with 50\% bead pixels from the
691 patch training set. The probability threshold was selected from
$\{0.30,0.40,0.50,0.60,0.70\}$. &
Probability threshold $=0.60$
\tabularnewline
\bottomrule
\end{tabular}
\end{adjustbox}
\end{table*}

The baseline comparison is not intended to optimize each family exhaustively. Its purpose is to test whether fixed appearance, morphology, and handcrafted-feature rules are sufficient for visible bead segmentation under the site-to-site variation in the dataset.

\subsection{Deep-Learning Architecture Screening and Training Protocol}
\label{sec:model_screening}

Architecture screening included U-Net, U-Net++,
Feature Pyramid Network (FPN), LinkNet, MAnet,
Pyramid Attention Network (PAN), and SegFormer-style
decoders paired with ResNet, ResNeXt, ResNeSt,
Dual Path Network (DPN), MobileNet, EfficientNet,
and Mix Transformer (MiT) encoder families. These encoder-decoder designs were chosen because they preserve or recover the fine spatial information needed to delineate small bead regions. The models spanned convolutional and transformer encoders and a wide capacity range (3.7-61.4~M parameters), allowing performance to be compared across diverse architecture families and model sizes. Encoders were initialized with ImageNet-pretrained weights when available.

The screening proceeded in two stages: all 21 configurations were first trained once using a fixed seed, and the leading configurations were then retrained with additional seeds to assess ranking stability. The selected model was used for the site-level analysis, qualitative visualization, and deployment applications that followed.

\subsubsection{Shared Training Protocol}
\label{sec:training_protocol}

All encoder-decoder models used the same training protocol. Input images were normalized with the standard ImageNet statistics, and training augmentation used horizontal and vertical flips, small rotations, and brightness and contrast perturbations. Validation and evaluation images were evaluated without random training augmentation. For the screening stage, the loss combined binary Dice and binary Focal terms (Equation \ref{eq:loss_workflow}).
\begin{equation}
  \mathcal{L}
  =
  \mathcal{L}_{\mathrm{Dice}}(\hat{Y},G)
  +
  \mathcal{L}_{\mathrm{Focal}}(\hat{Y},G),
  \label{eq:loss_workflow}
\end{equation}
In Equation \ref{eq:loss_workflow}, $G$ is the ground-truth mask. Models were optimized with AdamW at an initial learning rate of $3\times10^{-4}$ and weight decay $10^{-3}$, using a one-cycle learning-rate schedule with cosine annealing and 10\% warmup, for up to 80 epochs with early stopping on validation loss. The checkpoint with the lowest validation loss was retained for evaluation.

\subsubsection{Loss-Function Ablation}
\label{sec:loss_ablation_method}

After the architecture sweep, a loss-function ablation was performed on the three leading configurations (MAnet--ResNet-34, U-Net--EfficientNet-B4, and U-Net--MiT-B2), which include convolutional neural network (CNN) and transformer encoders. Three loss functions (Dice, binary cross-entropy (BCE)--Dice, and Dice--Focal) were each trained with three seeds under the same protocol to determine whether the ranking and final selection were sensitive to the training objective.

\subsubsection{Mask2Former Instance-Segmentation Comparison}
\label{sec:methods_m2f}

As an instance-segmentation comparison for the analysis in Section~\ref{sec:mask2former}, two pretrained Mask2Former~\cite{cheng2022mask2former} models with Swin backbones~\cite{liu2021swin} were fine-tuned: a Swin-Tiny variant ($47$M parameters) and a Swin-Small variant ($69$M parameters), both from Common Objects in Context (COCO)~\cite{lin2014coco} instance-segmentation checkpoints. Each model was fine-tuned for up to 50 epochs using AdamW with a learning rate of $10^{-4}$, weight decay of $0.05$, batch size 4, and a cosine schedule with $5\%$ warmup. Gradient norms were clipped at 1.0, and early stopping was applied to validation loss with patience of 15 epochs. The same parent-level split and light augmentation set were used as for the encoder--decoder models, with augmentation applied jointly to the image and all instance masks. Seed 17 was used to match the fixed encoder--decoder checkpoint used in the single-model comparison.

At inference, Mask2Former produced a fixed set of instance-mask queries with class scores. The class-score and overlap thresholds were tuned on the validation set, and the final thresholds are reported with the results. The predicted count was the number of bead-class instances, and the binary mask was the union of their pixels. Test-time augmentation was not applied, because combining instance predictions across transformed views requires additional cross-view instance matching.

\paragraph{Backbones.}
The pretrained checkpoints were \nolinkurl{facebook/mask2former-swin-tiny-coco-instance} and \nolinkurl{facebook/mask2former-swin-small-coco-instance}. A ResNet-101 variant would have provided a direct CNN comparison with U-Net, but its checkpoints were available in the original Detectron2 release rather than the Hugging Face Transformers collection used here. To avoid changing the framework and post-processing pipeline, Swin-Tiny was used as the closest comparison in model size.

\paragraph{Postprocessing Settings.}
\label{sec:m2f_postprocessing}
The Hugging Face \texttt{post\_process\_instance\_segmentation} routine includes an instance score threshold and an overlap area threshold. Both parameters were selected on the validation set. The score threshold was evaluated at $\{0.30,0.50,0.70,0.85\}$ and the overlap threshold was evaluated at $\{0.50,0.80,0.90,0.95\}$. The lowest validation mean absolute error (MAE) in bead count and highest validation Dice were obtained with a score threshold of 0.85 and an overlap threshold of 0.50 for both backbones. The library defaults are 0.50 and 0.80, respectively.

\subsection{Inference}
\label{sec:inference_outputs}

During inference, test-time augmentation (TTA) was performed by averaging predictions over eight forward passes. The implemented procedure spanned seven unique geometric transformations, with the $180^\circ$ rotation represented twice because the composition of horizontal and vertical reflections is equivalent to a $180^\circ$ rotation:
\begin{equation}
  \hat{Y}_{\mathrm{TTA}}(I)
  =
  \frac{1}{8}
  \sum_{k=1}^{8}
  T_k^{-1}\!\left(f_{\theta}(T_k(I))\right).
  \label{eq:tta_workflow}
\end{equation}
The seven unique transformations were the identity; horizontal, vertical, and main-diagonal (transpose) reflections; and rotations by $90^\circ$, $180^\circ$, and $270^\circ$. The averaged probability map was thresholded at $\tau$ using Eq.~\ref{eq:threshold} to obtain $M_{\tau}$. The operating threshold was selected on the validation set by maximizing validation Dice over candidate values from 0.30 to 0.80 in steps of 0.025, yielding $\tau=0.625$, which was then applied to the evaluation set. Threshold sensitivity and count-oriented operating points are treated separately in Section~\ref{sec:threshold_sensitivity}.

Pixel-level metrics (Dice, intersection over union (IoU), precision, and recall) were computed on $M_{\tau}$ directly; neither the minimum-area filter nor the watershed step preceded the pixel-level evaluation. Two counting procedures were reported. For connected-components counting, components smaller than 50 pixels were excluded. For watershed-based counting, watershed splitting was applied to $M_{\tau}$ (Section~\ref{sec:methods_watershed}), after which regions smaller than 50 pixels were removed. Bead-pixel area was read from $M_{\tau}$ directly and was unaffected by watershed, which repartitions foreground pixels without changing which pixels are counted as bead.

\subsection{Distance-Transform Watershed Splitting for Counting}
\label{sec:methods_watershed}

Connected-components (CC) labeling counts each connected region in $M_{\tau}$ as one bead, so two beads whose thresholded footprints merge into one component are under-counted. A distance-transform watershed step was used to separate them before counting. Let $D$ be the Euclidean distance transform of $M_{\tau}$, giving each foreground pixel its distance to the nearest background pixel. Local maxima of $D$, separated by at least $d$ pixels, were used as watershed seeds. Watershed segmentation was then performed on $-D$ within $M_{\tau}$, partitioning merged components at the narrow regions between adjacent beads. Regions below 50 pixels were dropped, and the final count was the number of remaining regions.

The separation parameter $d$ was tuned on the validation set by minimizing validation count MAE over $d \in \{3,5,7,9,11\}$ pixels, selecting $d=11$, which was then applied to the evaluation set. The step required no retraining and acted purely as post-processing on the binary mask. Quantitative comparison against connected-components counting is provided in Section~\ref{sec:watershed}. Both post-processing parameters were selected for the imagery used in this study and may require re-tuning for images collected at substantially different resolutions or camera distances.

\subsection{Model Behavior Diagnostics}
\label{sec:interpretability_methods}

Three diagnostic analyses were performed on the selected model: site clustering of encoder features, bead--background activation contrast, and cue perturbation. These analyses were not used for model selection. 
Full methods are provided below, and full results are provided in Section~\ref{sec:interpretability_results} and Fig.~\ref{fig:interpretability}.

\subsubsection{Encoder Embedding Analysis}

Let $F_i \in \mathbb{R}^{K \times h \times w}$ denote the deepest encoder feature tensor for evaluation patch $i$. A single feature vector was obtained by spatial average pooling.
\begin{equation}
  \mathbf{v}_i =
  \frac{1}{hw}
  \sum_{u=1}^{h}
  \sum_{v=1}^{w}
  F_i(:,u,v),
  \qquad
  \mathbf{v}_i \in \mathbb{R}^{K}.
  \label{eq:encoder_pooling}
\end{equation}
The vectors $\{\mathbf{v}_i\}_{i=1}^{N}$ were projected to two dimensions using t-distributed stochastic neighbor embedding (t-SNE). Because t-SNE is a visualization method rather than a formal separability test, a $k$ nearest neighbor site classification accuracy and a silhouette score were also computed from the unreduced embeddings. These measures provide compact summaries of site level structure.

\subsubsection{Bead Aligned Channel Analysis}

Feature maps were extracted from an EfficientNet encoder stage and two decoder stages. For channel $k$ in layer $\ell$, let $A_{i,\ell}^{k}$ denote the activation map for evaluation patch $i$. Let $M_i$ denote the corresponding ground truth bead mask. Each activation map was upsampled to the input resolution when needed and normalized within the patch after percentile clipping. This reduced the influence of extreme activation values. The bead and background activation contrast was computed as
\begin{equation}
  \begin{aligned} d_{i,\ell,k} &=
  \frac{1}{|M_i|}
  \sum_{(x,y)\in M_i}
  \widetilde{A}_{i,\ell}^{k}(x,y)
  \\
  &\quad - \frac{1}{|\overline{M_i}|}
  \sum_{(x,y)\in \overline{M_i}}
  \widetilde{A}_{i,\ell}^{k}(x,y),\end{aligned}
  \label{eq:channel_alignment_patch}
\end{equation}
where $\widetilde{A}_{i,\ell}^{k}$ is the normalized activation map and $\overline{M_i}$ denotes the background region. Positive values indicate higher activation over annotated bead pixels than over the background. Patch level contrasts were summarized within each site. Channels were then ranked using the site balanced contrast rather than a global average.

\subsubsection{Cue Perturbation Analysis}

Each image was processed in its original form and after controlled perturbations. The same trained model and operating threshold $\tau=0.625$ were used for all inputs. For perturbation type $p$, the change in Dice for patch $i$ was
\begin{equation}
  \Delta D_{i,p} =
  D\!\left(\widehat{M}(I_i^{p}),M_i\right)
  -
  D\!\left(\widehat{M}(I_i),M_i\right),
  \label{eq:perturbation_delta_dice}
\end{equation}
where $I_i$ is the original image, $I_i^{p}$ is the perturbed image, $\widehat{M}(\cdot)$ is the predicted binary mask, $M_i$ is the annotation mask, and $D(\cdot,\cdot)$ is the Dice coefficient. Mean effects and bootstrap 95\% confidence intervals were computed for each perturbation. A change in segmentation performance indicates that the modified cue carried information used by the model under the tested conditions.

\section{Results}

\subsection{Reference Baseline Comparison}
\label{sec:baseline-results}

\begin{figure*}[!tbp]
\centering
\includegraphics[width=\textwidth]{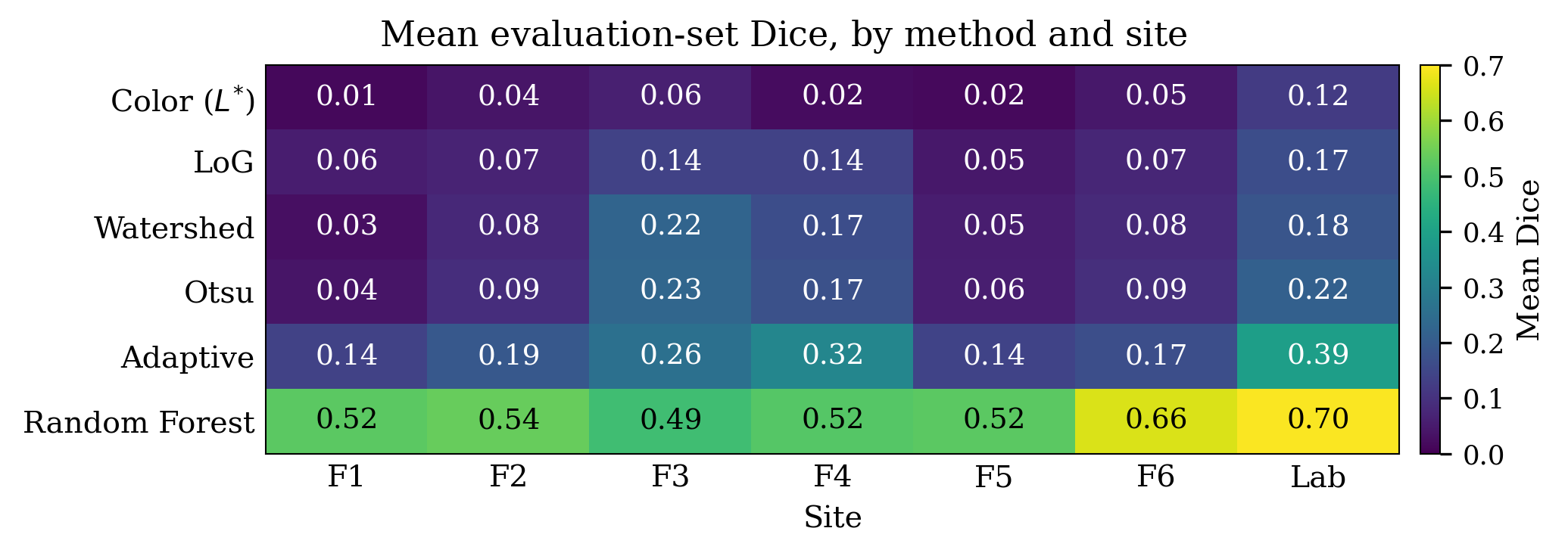}
\caption{Mean evaluation Dice by reference baseline and site. Baselines are ordered by overall mean Dice; F1--F6 are field sites, and Lab represents the laboratory specimens.}
\label{fig:baselines-heatmap}
\end{figure*}

Figure~\ref{fig:baselines-heatmap} shows the per-site evaluation Dice for the six reference baselines. Five methods achieved an overall mean Dice below 0.30. Adaptive thresholding produced the highest recall ($0.756$) but the lowest precision ($0.199$).

Random Forest was the strongest non-deep learning baseline, with a mean Dice of $0.618$ and mean IoU of $0.463$. However, its fragmented masks produced a count MAE of $40.8$ beads per patch. The classical methods performed best on the Lab specimens and the higher-contrast sites F3 and F4 but fell below 0.20 Dice on the more worn or textured sites F1, F5, and F6. Random Forest was more consistent across sites, with Dice ranging from 0.49 to 0.70, but all baselines remained well below the deep-learning models tested in this study.

\subsection{Architecture Screening and Model Selection}
\label{sec:architecture_screening_results}

\begin{figure*}[!tbp]
\centering
\includegraphics[width=0.8\linewidth]{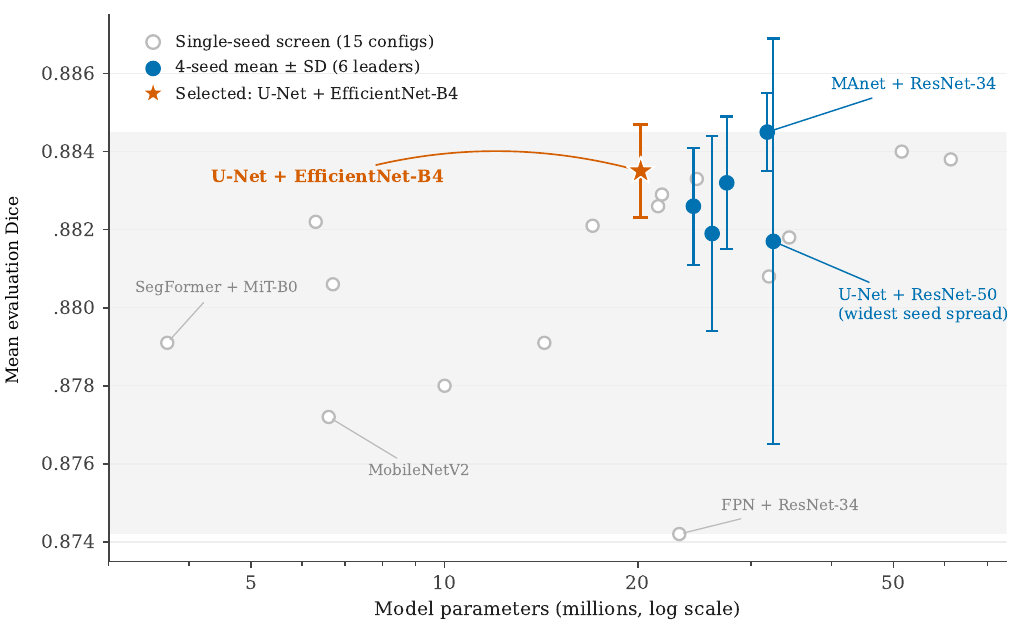}
\caption{Evaluation Dice and parameter count for the 21 segmentation configurations. Open markers show models evaluated with one seed. Filled markers show the six leading models evaluated with four seeds. Error bars show one standard deviation. The selected U-Net with EfficientNet-B4 model is marked with a star. Performance varied little across model sizes.}
\label{fig:architecture_sweep}
\end{figure*}

The screening compared 21 semantic segmentation configurations using the same data split, training procedure, and test time augmentation. The models covered several encoder and decoder families and ranged from $3.7$ to $61.4$ million parameters. Pixel metrics were calculated for each patch and then averaged over the 235 evaluation patches. Mask2Former was evaluated separately in Section~\ref{sec:mask2former} because it predicts individual bead instances rather than a single binary bead mask. Figure~\ref{fig:architecture_sweep} shows that architecture choice had little effect within the tested models. All 21 configurations fell within a Dice range of $0.014$, and larger models did not consistently perform better. To assess ranking stability, the six leading configurations were trained with four random seeds. Table~\ref{tab:multiseed} summarizes the four seed results. MAnet with ResNet-34 achieved the highest mean Dice of $0.8845 \pm 0.0010$. U-Net with EfficientNet-B4 followed closely with a mean Dice of $0.8835 \pm 0.0012$. The paired tests did not detect a significant difference from MAnet for four of the five comparison models. Only U-Net with ResNet-34 produced a significant difference. For U-Net with EfficientNet-B4, the mean Dice difference was only $0.0010$, and the paired test did not detect a significant difference ($p=0.28$). U-Net with EfficientNet-B4 was selected because it achieved nearly the same accuracy as the top ranked model while using about 36\% fewer parameters. It contained $20.2$ million parameters compared with $31.8$ million for MAnet with ResNet-34.

\begin{table*}[!tbp]
\centering
\caption{Performance of the six leading segmentation configurations. Values are the mean and standard deviation across four seeds. Pixel metrics were calculated for each patch and then averaged over the 235 evaluation patches.}
\label{tab:multiseed}
\small
\setlength{\tabcolsep}{5pt}
\begin{adjustbox}{max width=\linewidth}
\begin{tabular}{clrllcc}
\toprule
\textbf{Rank} &
\textbf{Configuration} &
\textbf{Params} &
\textbf{Dice} &
\textbf{IoU} &
\textbf{Precision} &
\textbf{Recall}
\tabularnewline
\midrule
1 & MAnet + ResNet-34
& 31.8
& $0.8845 \pm 0.0010$
& $0.7995 \pm 0.0016$
& 0.9126
& 0.8648
\tabularnewline

2 & U-Net + EfficientNet-B4
& 20.2
& $0.8835 \pm 0.0012$
& $0.7970 \pm 0.0017$
& 0.9069
& 0.8678
\tabularnewline

3 & U-Net + MiT-B2
& 27.5
& $0.8832 \pm 0.0017$
& $0.7970 \pm 0.0021$
& 0.9060
& 0.8694
\tabularnewline

4 & U-Net + ResNet-34
& 24.4
& $0.8826 \pm 0.0015$
& $0.7963 \pm 0.0025$
& 0.9127
& 0.8614
\tabularnewline

5 & U-Net++ + ResNet-34
& 26.1
& $0.8819 \pm 0.0025$
& $0.7957 \pm 0.0033$
& 0.9142
& 0.8599
\tabularnewline

6 & U-Net + ResNet-50
& 32.5
& $0.8817 \pm 0.0052$
& $0.7949 \pm 0.0076$
& 0.9161
& 0.8571
\tabularnewline
\bottomrule
\end{tabular}
\end{adjustbox}
\end{table*}

Table~\ref{tab:paired_tests} presents the paired comparisons of each leading configuration with MAnet using a ResNet-34 encoder, which achieved the highest mean Dice in the four-seed comparison. Each comparison used the same four random seeds. Positive values of $\Delta$ Dice indicate higher mean performance for MAnet with ResNet-34. These tests are exploratory because only four common seeds were available. The reported $p$ values were not adjusted for multiple comparisons. They should therefore be interpreted as supporting evidence rather than as tests of statistical equivalence.

\begin{table*}[!tbp]
\centering
\caption{Paired seed level Dice comparisons with MAnet using a ResNet-34 encoder. Each comparison used the same four random seeds. Positive $\Delta$ Dice indicates higher mean Dice for MAnet with ResNet-34. The reported $p$ values are unadjusted.}
\label{tab:paired_tests}
\small
\setlength{\tabcolsep}{6pt}
\begin{adjustbox}{max width=\linewidth}
\begin{tabular}{lrrr}
\toprule
\textbf{Comparison model} & \textbf{$\Delta$ Dice} &
\textbf{$t$} & \textbf{$p$}
\tabularnewline
\midrule
U-Net + EfficientNet-B4   & 0.0010 & 1.304 & 0.2832
\tabularnewline
U-Net + MiT-B2            & 0.0013 & 1.358 & 0.2675
\tabularnewline
U-Net + ResNet-34         & 0.0020 & 3.897 & 0.0300
\tabularnewline
U-Net++ + ResNet-34       & 0.0026 & 2.523 & 0.0859
\tabularnewline
U-Net + ResNet-50         & 0.0029 & 1.042 & 0.3739
\tabularnewline
\bottomrule
\end{tabular}
\end{adjustbox}
\end{table*}

\subsection{Loss Function Ablation}
\label{sec:loss_ablation_results}

\begin{figure*}[!tbp]
\centering
\includegraphics[width=0.6\linewidth]{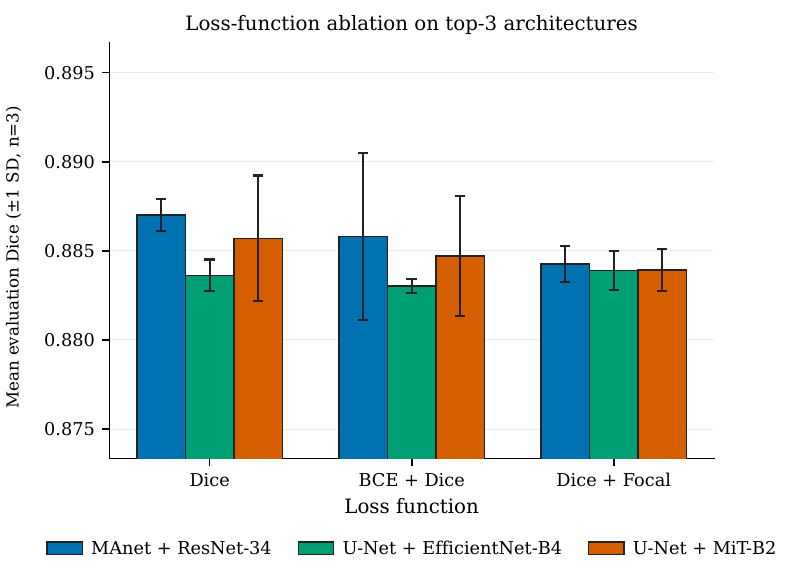}
\caption{Loss-function ablation for the top three segmentation architectures. Bars show mean evaluation Dice across three random seeds, and error bars show $\pm 1$ standard deviation.}
\label{fig:loss_ablation}
\end{figure*}

The three leading configurations from Section~\ref{sec:loss_ablation_method} were trained with Dice, BCE--Dice, and Dice--Focal losses using three random seeds. Figure~\ref{fig:loss_ablation} shows that Dice loss performed best for MAnet with ResNet-34 and U-Net with MiT-B2. Their mean Dice values were $0.8870 \pm 0.0009$ and $0.8857 \pm 0.0035$, respectively. For U-Net with EfficientNet-B4, Dice and Dice--Focal produced nearly identical results, with mean Dice values of $0.8836 \pm 0.0009$ and $0.8839 \pm 0.0011$. BCE--Dice fell below Dice loss for all three configurations and showed greater variation for MAnet with ResNet-34. Dice loss was adopted because it performed best for two configurations and nearly matched Dice--Focal for U-Net with EfficientNet-B4. U-Net with EfficientNet-B4 was retained because it used about 36\% fewer parameters than MAnet with ResNet-34 while giving a mean Dice only about $0.003$ lower. Under Dice loss, its three seed mean evaluation Dice was $0.8836 \pm 0.0009$. Seed 17 was retained as the fixed checkpoint used for the subsequent benchmark analyses; its Dice on the evaluation partition was $0.8843$. The operating threshold $\tau=0.625$ was selected using validation Dice and then applied to the evaluation set. The full threshold analysis is presented in ~\ref{sec:threshold_sensitivity}.

\subsection{Per-Site Performance Variation}
\label{sec:per_site_results}

\begin{figure*}[!tbp]
\centering
\includegraphics[width=0.6\linewidth]{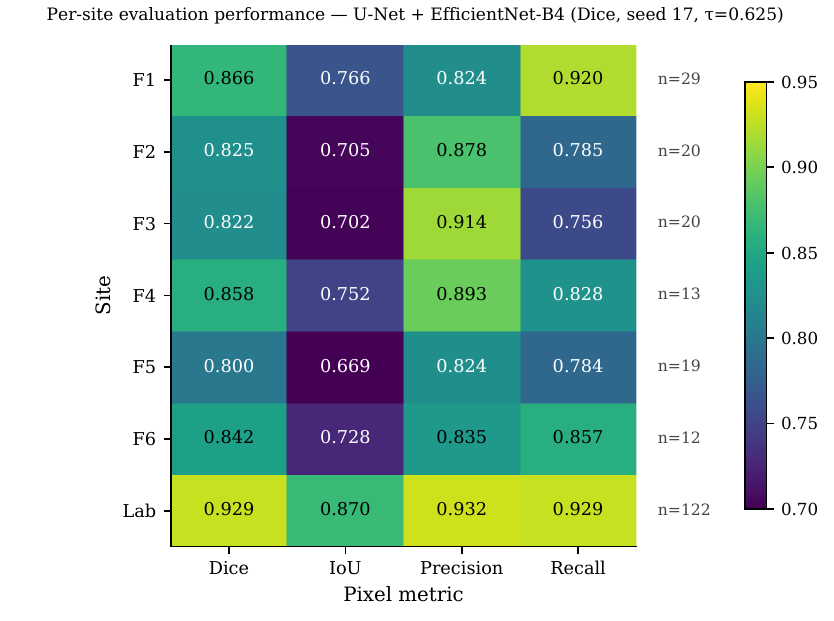}
\caption{Pixel performance of the selected model at each site in the evaluation set.}
\label{fig:final_model_site_heatmap}
\end{figure*}

Table~\ref{tab:per_site_final_v2} summarizes the performance of U-Net with EfficientNet-B4 using Dice loss, seed 17, 8-way TTA, and $\tau=0.625$. Pixel metrics were calculated from the binary ground-truth masks, while count metrics used the number of annotated beads. Pixel performance was highest for the Lab site, with Dice $0.929$, and lowest for F5, with Dice $0.800$. The field-site Dice values ranged from $0.800$ to $0.866$, showing that the model remained reasonably consistent across different surfaces and imaging conditions. Count accuracy followed a different pattern. F6 had the lowest count MAE at $0.83$ beads per patch, while F3 and F4 had the highest values at $4.25$ and $3.54$. The Lab site also had a relatively high count MAE of $3.36$ despite its strong pixel performance. These sites contained more closely spaced beads, which were often merged into single connected components. Across the full evaluation set, Dice was $0.884$, count MAE was $2.85$ beads per patch, and mean count error was $-1.75$, showing a systematic undercount. Count correlation was also lower at the dense sites F3 and F4. Despite accurate bead segmentation across sites, connected-components counting becomes less reliable when beads touch. This limitation motivates the instance-separation analysis presented in Section~\ref{sec:mask2former}. A complete visual comparison of the site level pixel metrics is provided in Fig.~\ref{fig:final_model_site_heatmap}.

\begin{table*}[!tbp]
\centering
\caption{Per-site evaluation performance of the selected U-Net with EfficientNet-B4 model using Dice loss, seed 17, 8-way TTA, and $\tau=0.625$. Pixel metrics use the binary ground-truth masks, while count metrics use the number of annotated beads.}
\label{tab:per_site_final_v2}
\small
\setlength{\tabcolsep}{4pt}
\begin{adjustbox}{max width=\linewidth}
\begin{tabular}{lccccccccc}
\toprule
Site & $n$ & Dice & IoU & Prec. & Rec. & MAE & RMSE & $r$ & Mean err.
\tabularnewline
\midrule
F1 & 29 & 0.8658 & 0.7662 & 0.8235 & 0.9200 & 1.59 & 2.46 & 0.993 & -0.28
\tabularnewline
F2 & 20 & 0.8251 & 0.7048 & 0.8780 & 0.7845 & 1.75 & 2.20 & 0.855 & +0.05
\tabularnewline
F3 & 20 & 0.8223 & 0.7020 & 0.9141 & 0.7562 & 4.25 & 4.85 & 0.568 & -3.15
\tabularnewline
F4 & 13 & 0.8576 & 0.7515 & 0.8932 & 0.8281 & 3.54 & 4.44 & 0.790 & -2.77
\tabularnewline
F5 & 19 & 0.7998 & 0.6693 & 0.8241 & 0.7842 & 2.00 & 2.51 & 0.928 & +0.95
\tabularnewline
F6 & 12 & 0.8418 & 0.7279 & 0.8351 & 0.8574 & 0.83 & 1.29 & 0.975 & +0.67
\tabularnewline
Lab & 122 & 0.9288 & 0.8695 & 0.9321 & 0.9290 & 3.36 & 6.03 & 0.978 & -2.72
\tabularnewline
\midrule
\textbf{All} & \textbf{235} & \textbf{0.8843} &
\textbf{0.7985} & \textbf{0.8967} & \textbf{0.8799} &
\textbf{2.85} & \textbf{4.87} & \textbf{0.966} &
\textbf{-1.75}
\tabularnewline
\bottomrule
\end{tabular}
\end{adjustbox}
\end{table*}

Figure~\ref{fig:final_model_site_heatmap} summarizes site-level segmentation performance. The laboratory specimens achieved the highest Dice and IoU. The field sites showed more variation across pavement texture, bead condition, and image contrast.

\subsection{Qualitative Results and Failure Cases}
\label{app:qualitative_results}

Representative evaluation patches were selected by sorting the evaluation set by annotated bead count. Examples were sampled from the high, median, and low density portions of the distribution. The examples came from different acquisition sites.

\begin{figure*}[!tbp]
\centering
\includegraphics[width=0.8\linewidth]{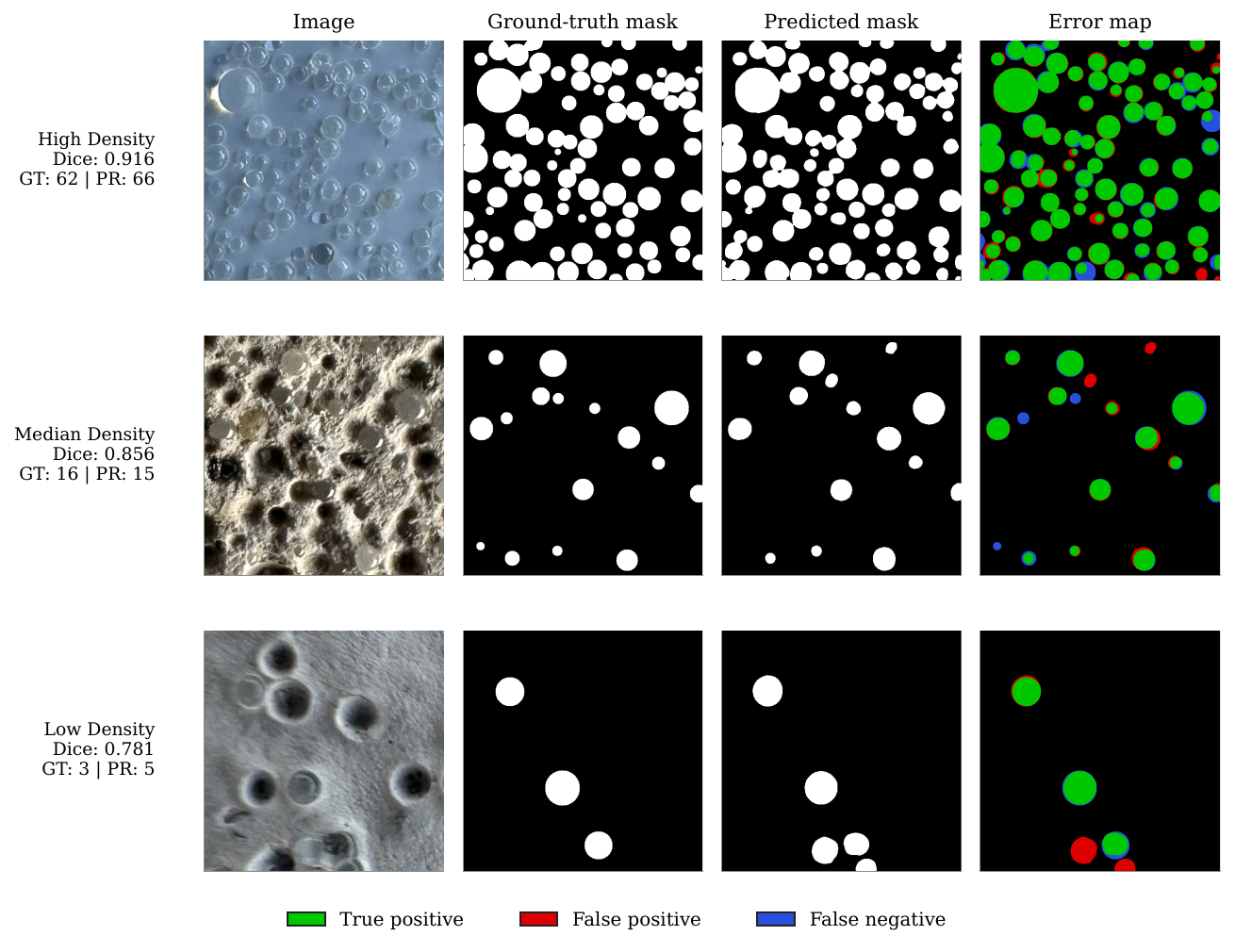}
\caption{Representative predictions from the selected U-Net with EfficientNet-B4 model using Dice loss and seed 17. Rows show high, median, and low density evaluation patches from different sites. Green shows true positive bead pixels, red shows false positive pixels, and blue shows false negative pixels. Predictions were obtained from the averaged test time augmentation output using $\tau=0.625$.}
\label{fig:prediction_story}
\end{figure*}

Figure~\ref{fig:prediction_story} shows the RGB image, ground truth mask, predicted mask, and pixel error map for each example. The high density example shows that the model recovered most bead regions with good agreement with the annotation. The median density example contains both missed bead pixels and false detections. In the low density example, the model detected the annotated beads but also classified a bright surface feature as a bead. Because the patch contained few beads, this single false detection had a large effect on its count.

The main errors were missed beads under difficult texture or contrast conditions and false detections on bright surface features. Even in these cases, the predicted masks remained close to the overall annotation structure.

\subsection{Interpretability and Representation Analysis}
\label{sec:interpretability_results}

Three diagnostics of the selected model are reported in full below (Figure~\ref{fig:interpretability}) and summarized here. A t-SNE embedding of pooled encoder features groups the evaluation patches by acquisition site ($k$-NN site accuracy of 1.00), showing that the encoder captures the site-level appearance differences that drive the per-site performance variation reported above. Channel-alignment analysis shows bead-selective internal channels emerging with depth, strongest at the penultimate decoder layer. Cue-perturbation analysis shows the model is robust to uniform brightness shifts but sensitive to high-frequency spatial detail. Global blur produces the largest Dice drop, while blurring bead regions, blurring background regions, and grayscale conversion produce smaller, comparable drops, indicating that the model draws on local detail from both bead and background regions rather than on brightness or any single cue. Together, the diagnostics are consistent with segmentation driven by local image detail rather than shortcuts tied to any single appearance cue.

\subsubsection{Full Diagnostic Results}

\begin{figure*}[!tbp]
\centering
\begin{subfigure}[t]{0.48\linewidth}
  \centering
  \includegraphics[width=\linewidth]{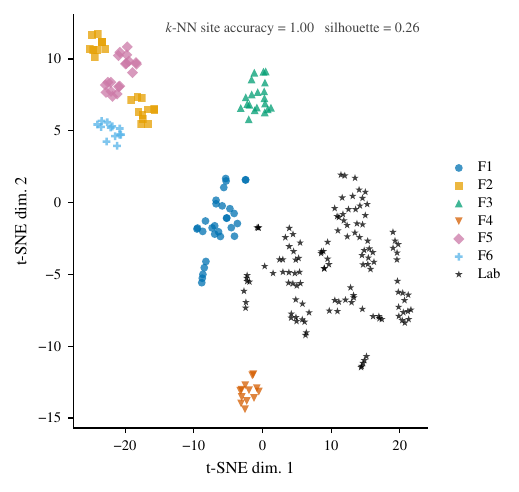}
  \caption{Encoder embedding colored by site.}
  \label{fig:interp_embedding}
\end{subfigure}
\hfill
\begin{subfigure}[t]{0.48\linewidth}
  \centering
  \includegraphics[width=\linewidth]{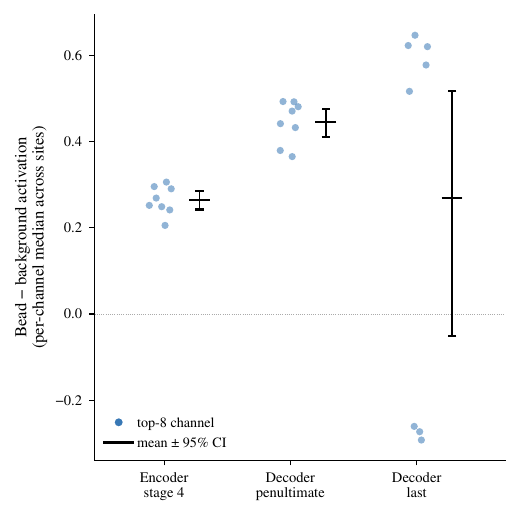}
  \caption{Channels with the strongest alignment to bead regions.}
  \label{fig:interp_channels}
\end{subfigure}

\vspace{0.6em}

\begin{subfigure}[t]{0.65\linewidth}
  \centering
  \includegraphics[width=0.8\linewidth]{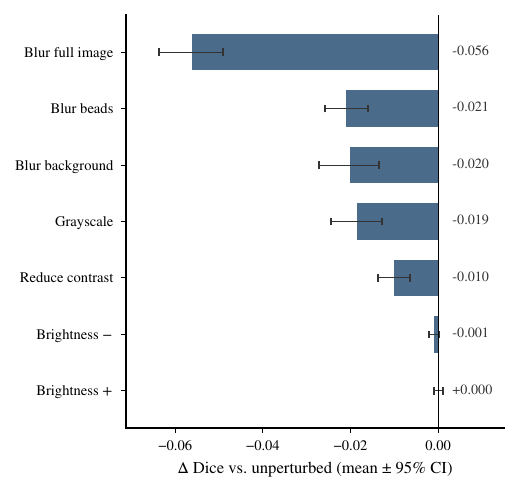}
  \caption{Effect of cue perturbations on evaluation Dice.}
  \label{fig:interp_perturb}
\end{subfigure}

\caption{Model behavior diagnostics for U-Net with EfficientNet-B4 using Dice loss, seed 17, and $\tau=0.625$.}
\label{fig:interpretability}
\end{figure*}

Three properties of the network were examined. These were the organization of evaluation patches in the encoder feature space, the alignment of internal channels with bead regions, and the effect of controlled image changes on segmentation performance. The results are summarized in Figure~\ref{fig:interpretability}.

Panel~(a) shows a t-SNE projection of the pooled encoder features for the 235 evaluation patches. Markers are colored by acquisition site. The summary in the panel reports the five nearest neighbor site classification accuracy and the silhouette score. Both were computed on the unreduced representation after retaining 50 principal components. The encoder features showed clear grouping by site. The site classifier achieved an accuracy of 1.00 and the silhouette score was 0.26. The laboratory patches occupied one broad region, while the field sites generally formed tighter groups. The encoder thus retained site-specific appearance information.

Panel~(b) reports the channels with the strongest alignment to bead regions at three network depths. For each channel, the median site level difference between bead and background activations was computed. The eight highest ranked channels at each layer are shown with their mean and bootstrap 95\% confidence interval. Encoder stage 4 contained channels with a moderate positive bead and background contrast, with a mean near 0.26. The penultimate decoder layer showed the strongest and most consistent alignment, with a mean near 0.45. The final decoder layer contained both bead selective channels and channels with stronger background responses.

Panel~(c) summarizes the cue perturbation analysis. Each evaluation patch was processed after seven controlled image changes. The change in Dice was calculated relative to the original image and averaged across patches. The bars show the mean and bootstrap 95\% confidence interval from 4{,}000 resamples. Global blur produced the largest performance drop, with $\Delta$Dice $=-0.056$. Blur applied only to bead regions and only to background regions produced similar drops of $-0.021$ and $-0.020$. Grayscale conversion reduced Dice by $0.019$, while lower global contrast reduced it by $0.010$. Uniform brightness changes of $\pm25$ intensity units produced little change. The model was more sensitive to local spatial detail than to absolute brightness. Similar effects from bead and background blur indicate that the model used information from both regions.

\subsection{Threshold Sensitivity and Operating-Point Selection}
\label{sec:threshold_sensitivity}

The segmentation model produces a continuous bead-presence probability map, so a threshold $\tau$ must be applied to obtain a binary mask and, from it, a bead count. Candidate thresholds from $0.300$ to $0.800$ in increments of $0.025$ were evaluated on the validation set, and the resulting threshold was applied to the evaluation set; evaluation-set performance was not used to choose $\tau$. All evaluations used the selected configuration described above (U-Net + EfficientNet-B4, Dice loss, seed 17, 8-way TTA). Count metrics throughout this paper use the annotation-count convention: each LabelMe annotation is one bead.

\begin{figure*}[!tbp]
\centering
\includegraphics[width=0.7\linewidth]{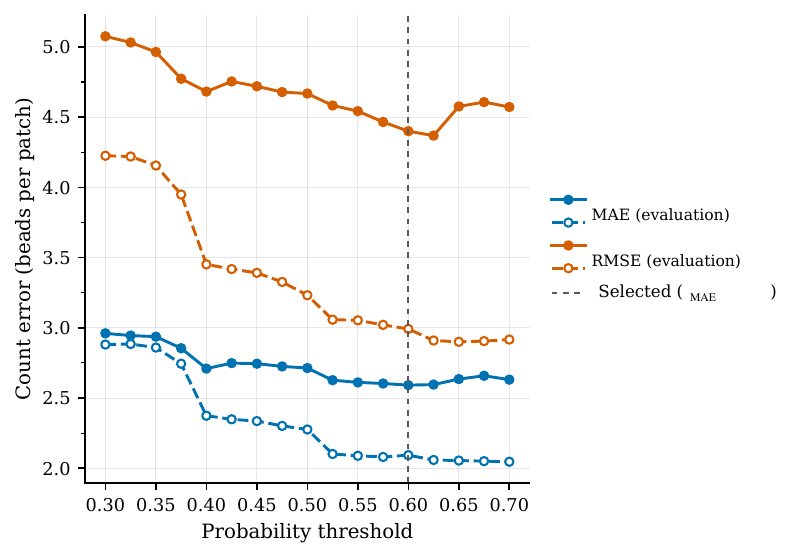}
\caption{Threshold sensitivity of bead-count error for the selected model (U-Net + EfficientNet-B4, Dice loss, seed 17, 8-way TTA), under the annotation-count convention. Solid lines show validation values and dashed lines show evaluation values. The vertical dashed line marks the validation-selected count-MAE optimum, $\tau=0.800$. The minimum is shallow (validation count MAE varies by less than $0.10$ beads per patch across $\tau \in [0.70, 0.80]$), so threshold tuning alone cannot resolve the residual count error.}
\label{fig:threshold_count_errors_v2}
\end{figure*}

Pixel-level metrics vary smoothly and weakly with $\tau$. Dice and IoU show a broad plateau between $\tau=0.50$ and $\tau=0.65$, and validation Dice is maximized at $\tau=0.625$ (evaluation Dice $0.884$, IoU $0.799$). Count error behaves differently. As shown in Figure~\ref{fig:threshold_count_errors_v2}, count MAE and RMSE decrease gradually toward a shallow minimum near $\tau=0.70$--$0.80$; the count-optimal threshold on validation, $\tau=0.800$, resulted in an evaluation count MAE of $2.83$ beads per patch. A comparison of thresholds selected by different validation criteria (Table~\ref{tab:threshold_metric_selection_v2}) shows the same result from another angle. The count-optimal threshold ($\tau=0.800$) reduced evaluation count MAE by only $0.02$ beads per patch relative to $\tau=0.625$, while lowering pixel Dice from $0.884$ to $0.879$. The threshold $\tau=0.625$ was retained because it lay within the Dice plateau with essentially no loss in count accuracy. The key conclusion is not the choice of threshold but the count-error floor: connected-components counting systematically merges touching beads (mean count error $-1.75$ at $\tau=0.625$), and no threshold in the searched range resolved the merging error. Resolving this residual error requires an explicit instance-separation step, which was evaluated next.

\begin{table*}[!tbp]
\centering
\caption{Comparison of operating thresholds selected using validation criteria. Evaluation count accuracy is reported against annotation counts. The lowest count MAE, lowest count RMSE, highest count correlation, and highest precision all selected $\tau=0.800$.}
\label{tab:threshold_metric_selection_v2}
\small
\setlength{\tabcolsep}{5pt}
\renewcommand{\arraystretch}{1.05}
\begin{adjustbox}{max width=\linewidth}
\begin{tabular}{lcccc}
\toprule
Selection rule & Threshold & MAE & RMSE & $r$
\tabularnewline
\midrule
Highest validation Dice   & 0.625 & 2.85 & 4.87 & 0.9656
\tabularnewline
Highest validation IoU    & 0.600 & 2.99 & 5.17 & 0.9582
\tabularnewline
Highest validation recall & 0.300 & 3.77 & 6.84 & 0.9081
\tabularnewline
Count criteria and highest precision & 0.800 & 2.83 & 4.47 & 0.9796
\tabularnewline
\bottomrule
\end{tabular}
\end{adjustbox}
\end{table*}

\subsection{Distance Transform Watershed for Touching Beads}
\label{sec:watershed}

The per-site analysis in Section~\ref{sec:per_site_results} and the threshold analysis in Section~\ref{sec:threshold_sensitivity} identified the same counting problem. When two touching beads form one region in the binary prediction, connected-components labeling counts them as one bead. This produced a mean count error of $-1.75$ beads per patch at $\tau=0.625$ on the evaluation set.

A separate check of the ground truth masks showed that this problem was also present in the annotations. At least one pair of bead masks merged in $50.6\%$ of the evaluation patches. Across the full evaluation set, connected-components counting of the ground truth masks recovered only $4{,}238$ components for the $4{,}755$ annotated beads, an undercount of $517$ beads, or $10.9\%$ of all annotations. Merging was most common at the Lab site, followed by F4. Threshold adjustment cannot recover separate beads after they have formed one binary region.

To address this limitation, distance-transform watershed was used to separate touching beads. The distance transform assigns each foreground pixel its distance from the nearest background pixel. Peaks usually form near the centers of individual beads, even when their outer regions touch. Local maxima separated by at least $d$ pixels were used as watershed seeds. The watershed then divided each merged region at the narrow area between neighboring beads. Each resulting region was counted as one bead. Regions smaller than $50$ pixels were removed, which matched the minimum area filter used for connected components counting.

The value of $d$ was selected using the validation set. Values of $d \in \{3,5,7,9,11\}$ pixels were tested. Smaller values produced more splits and sometimes caused overcounting. Larger values produced fewer splits and left more beads merged. The lowest validation count MAE was obtained at $d=11$, with an MAE of $1.87$ beads per patch. This value was then applied to the evaluation set without further adjustment. Table~\ref{tab:watershed_comparison} compares connected components and watershed counting.

\begin{table*}[!tbp]
\centering
\caption{Effect of distance transform watershed on bead count accuracy. The baseline uses U-Net with EfficientNet-B4, Dice loss, seed 17, 8-way TTA, and $\tau=0.625$. Watershed uses a minimum seed separation of $d=11$ pixels selected on the validation set. Count metrics use annotation count ground truth.}
\label{tab:watershed_comparison}
\small
\setlength{\tabcolsep}{4pt}
\renewcommand{\arraystretch}{1.05}
\begin{adjustbox}{max width=\linewidth}
\begin{tabular}{llrrrr}
\toprule
Method & Split & MAE & RMSE & Mean err. & $r$
\tabularnewline
\midrule
U-Net + CC                 & val  & 2.85 & 5.54 & $-1.87$ & 0.969
\tabularnewline
U-Net + CC                 & evaluation & 2.85 & 4.87 & $-1.75$ & 0.966
\tabularnewline
\midrule
U-Net + watershed ($d=11$) & val  & 1.87 & 3.29 & $-0.11$ & 0.983
\tabularnewline
U-Net + watershed ($d=11$) & evaluation & \textbf{1.68} &
\textbf{2.63} & \textbf{$+0.17$} & \textbf{0.984}
\tabularnewline
\bottomrule
\end{tabular}
\end{adjustbox}
\end{table*}

Watershed produced a clear improvement on the evaluation set. Count MAE decreased from $2.85$ to $1.68$ beads per patch, which is a reduction of $41\%$. Count RMSE decreased from $4.87$ to $2.63$, which is a reduction of $46\%$. Count correlation increased from $0.966$ to $0.984$. The mean count error also changed from $-1.75$ to $+0.17$ beads per patch. Watershed thus corrected most of the systematic undercount caused by merged beads.

Table~\ref{tab:watershed_per_site} shows the results for each site. The largest improvement occurred at the Lab site, where count MAE decreased from $3.36$ to $1.16$ beads per patch. Smaller improvements were observed at F3, F4, F5, and F6. F2 remained unchanged, while F1 increased slightly from $1.59$ to $1.72$ beads per patch. Watershed is particularly useful in images containing touching beads. It has little effect when beads are already separated and may introduce a small number of unnecessary splits.

\begin{table*}[!tbp]
\centering
\caption{Per site evaluation count MAE before and after distance transform watershed with $d=11$. Negative values of $\Delta$ MAE indicate an improvement.}
\label{tab:watershed_per_site}
\small
\setlength{\tabcolsep}{6pt}
\renewcommand{\arraystretch}{1.05}
\begin{adjustbox}{max width=\linewidth}
\begin{tabular}{lrrrr}
\toprule
Site & $n$ & MAE (CC) & MAE (watershed) & $\Delta$ MAE
\tabularnewline
\midrule
F1   & 29  & 1.59 & 1.72 & $+0.14$
\tabularnewline
F2   & 20  & 1.75 & 1.75 & $\phantom{+}0.00$
\tabularnewline
F3   & 20  & 4.25 & 4.00 & $-0.25$
\tabularnewline
F4   & 13  & 3.54 & 3.38 & $-0.15$
\tabularnewline
F5   & 19  & 2.00 & 1.84 & $-0.16$
\tabularnewline
F6   & 12  & 0.83 & 0.75 & $-0.08$
\tabularnewline
Lab  & 122 & 3.36 & 1.16 & $\mathbf{-2.20}$
\tabularnewline
\midrule
\textbf{All} & \textbf{235} & \textbf{2.85} &
\textbf{1.68} & $\mathbf{-1.17}$
\tabularnewline
\bottomrule
\end{tabular}
\end{adjustbox}
\end{table*}

Watershed still depends on the quality of the binary prediction. If the prediction does not preserve enough separation between adjacent beads, the distance map may form only one peak and the split may fail. This is most likely when beads overlap strongly. The value of $d=11$ also reflects the bead sizes and image resolution used in this study. It may need to be adjusted for other imaging conditions. Even with these limitations, watershed adds only a few milliseconds per patch, requires no retraining, and substantially improves count accuracy. U-Net with watershed at $d=11$ served as the counting pipeline for deployment.

\subsection{Mask2Former: End-to-End Instance Segmentation}
\label{sec:mask2former}

The watershed analysis showed that the touching bead counting error can be substantially reduced through classical post-processing of the binary mask. A natural alternative is to use an end-to-end instance-segmentation model in which each predicted instance is a separate mask from the start. This subsection evaluates whether such a model can achieve count accuracy comparable to U-Net + watershed.

Two pretrained Mask2Former~\cite{cheng2022mask2former} variants were fine-tuned: a Swin-Tiny backbone ($47$M parameters) and a Swin-Small backbone ($69$M parameters). Because U-Net's operating threshold was tuned on validation, Mask2Former's two post-processing thresholds were tuned the same way rather than left at library defaults. The tuning grid is described in Section~\ref{sec:m2f_postprocessing}, and Table~\ref{tab:m2f_vs_unet} compares the methods using validation-selected operating points and the default Mask2Former settings.

\begin{table*}[!tbp]
\centering
\caption{Count-accuracy comparison between U-Net and Mask2Former at their validation-selected operating points on the evaluation set ($n=235$ patches; annotation-count ground truth). All models shown are the seed-17 checkpoints. U-Net is reported with connected-components (CC) counting and distance-transform watershed splitting, whereas Mask2Former is reported using validation-tuned post-processing. Default-setting results are included in the table, and the tuning grid is provided under Postprocessing Settings.}
\label{tab:m2f_vs_unet}
\small
\setlength{\tabcolsep}{5pt}
\renewcommand{\arraystretch}{1.05}
\begin{adjustbox}{max width=\linewidth}
\begin{tabular}{lrrrr}
\toprule
Method & Params (M) & MAE & RMSE & $r$ \\
\midrule
U-Net + CC                   & 20.2 & 2.85 & 4.87 & 0.966 \\
U-Net + watershed ($d{=}11$) & 20.2 & 1.68 & 2.63 & 0.984 \\
\midrule
Mask2Former + Swin-T default & 47   & 3.63 & 5.31 & 0.972 \\
Mask2Former + Swin-S default & 69   & 4.58 & 7.15 & 0.948 \\
Mask2Former + Swin-T (tuned) & 47   & 1.59 & 2.55 & 0.986 \\
Mask2Former + Swin-S (tuned) & 69   & 1.87 & 3.05 & 0.981 \\
\bottomrule
\end{tabular}
\end{adjustbox}
\end{table*}

\subsubsection{Default and Selected Settings}

The postprocessing settings had a large effect on the Mask2Former results. With the default settings, Mask2Former with Swin Tiny produced an overcount on 194 of the 235 evaluation patches. The mean count error was $+3.49$ beads per patch because more than one instance query could respond to the same bead. Threshold tuning reduced these repeated responses. Evaluation count MAE decreased from 3.63 to 1.59 beads per patch, while pixel Dice increased from 0.868 to 0.877. The larger Swin Small model showed the same general pattern. The default results reflect both the model output and the choice of postprocessing settings. Table~\ref{tab:m2f_vs_unet} summarizes the count comparison between U-Net and Mask2Former using the library-default and validation-selected postprocessing settings.

With both methods tuned on the validation set, Mask2Former--Swin-T and U-Net + watershed achieved similar count accuracy: evaluation MAE was $1.59$ and $1.68$ beads per patch, respectively, while count correlation was $0.986$ and $0.984$. For pixel-level segmentation, U-Net retained a small advantage (Dice $0.884$ versus $0.877$). The two approaches reach comparable count accuracy by different routes: U-Net learns a binary mask and recovers instances with a classical distance-transform step, while Mask2Former learns instances directly. Mask2Former-Swin-T uses $2.3\times$ the parameters of U-Net + EfficientNet-B4, whereas the watershed step adds no learned parameters. Given comparable count accuracy, the binary segmentation pipeline with classical splitting is the more parameter-efficient choice and is adopted for the deployment-oriented results. The Mask2Former comparison also shows that an independent instance-aware architecture reaches a similar accuracy when tuned comparably.

\section{Illustrative Field and Laboratory Applications}
\label{sec:demonstrations}

The workflow was applied to in-service pavement markings and laboratory specimens as illustrative examples of spatial and temporal bead assessment. The field application measured how bead coverage changed across the marking width. The laboratory application measured how bead coverage changed with repeated tire loading. No independent annotations were prepared for these illustrative application images, so the results show the practical use of the workflow rather than provide an additional accuracy evaluation.

\begin{figure*}[!tbp]
\centering

\begin{subfigure}[b]{0.48\textwidth}
\centering
\includegraphics[width=\linewidth]{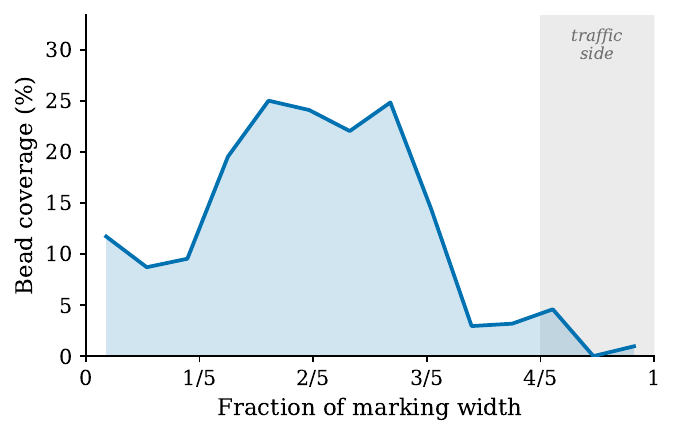}
\caption{Transverse bead coverage at field site}
\label{fig:rochert_profile}
\end{subfigure}
\hfill
\begin{subfigure}[b]{0.48\textwidth}
\centering
\includegraphics[width=\linewidth]{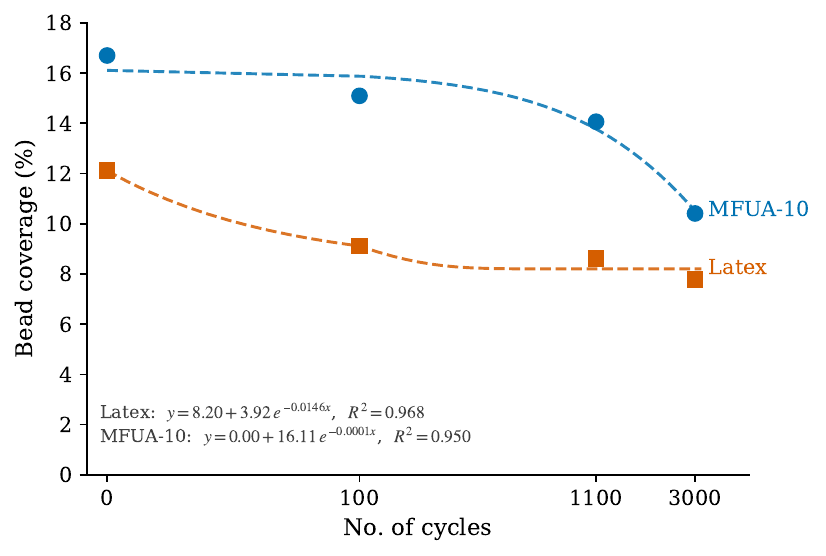}
\caption{Bead coverage during laboratory wear}
\label{fig:lab_bead_loss}
\end{subfigure}

\caption{Demonstration of the workflow under field and laboratory conditions: (a) bead coverage across the marking width at a field site in Rochert, Minnesota, USA; (b) bead coverage of two marking materials during repeated tire loading.}
\label{fig:field_lab_demo}
\end{figure*}

Figure~\ref{fig:field_lab_demo} shows one representative field profile and the laboratory wear results. In the field section shown, bead coverage was highest near the center of the marking and decreased toward the traffic side. In the laboratory, coverage decreased with increasing wear for both marking materials. The latex paint showed a faster initial decline, while MFUA 10 decreased more gradually. These examples show that the workflow can measure both spatial bead distribution and changes in bead coverage over time. Complete field profiles and additional discussion are provided in Section~\ref{sec:field_coverage_details}. The complete field profiles are shown in Fig.~\ref{fig:coverage_profiles_supp}, and the other field marking views are shown in Fig.~\ref{fig:osageview_supp}.

\subsection{Transverse Bead Coverage at Field Sites}
\label{sec:field_coverage_details}

Close range images were collected across the marking width at seven Minnesota field sites: Rochert, Osage, Moorhead, Sandstone, Hibbing, Mountain Iron, and Floodwood. Each site contained between 14 and 45 images. Image position was normalized using $(i-0.5)/n$, where $i$ is the image position and $n$ is the total number of images. This placed all sites on a common width scale from 0 to 1.

\begin{figure*}[!tbp]
\centering

\begin{subfigure}[b]{0.39\textwidth}
\includegraphics[width=\linewidth]{figures/coverage_site1_rochert.pdf}
\caption{Rochert}
\end{subfigure}
\hfill
\begin{subfigure}[b]{0.39\textwidth}
\includegraphics[width=\linewidth]{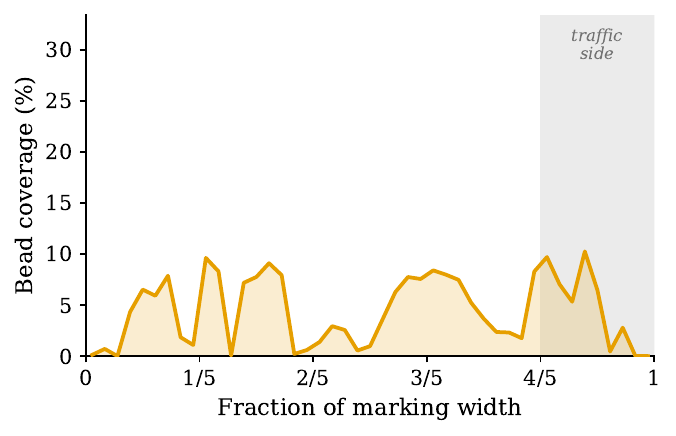}
\caption{Osage}
\end{subfigure}

\vspace{1pt}

\begin{subfigure}[b]{0.39\textwidth}
\includegraphics[width=\linewidth]{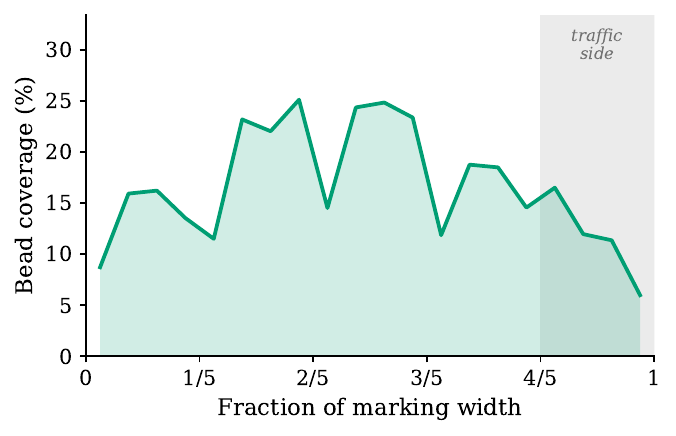}
\caption{Moorhead}
\end{subfigure}
\hfill
\begin{subfigure}[b]{0.39\textwidth}
\includegraphics[width=\linewidth]{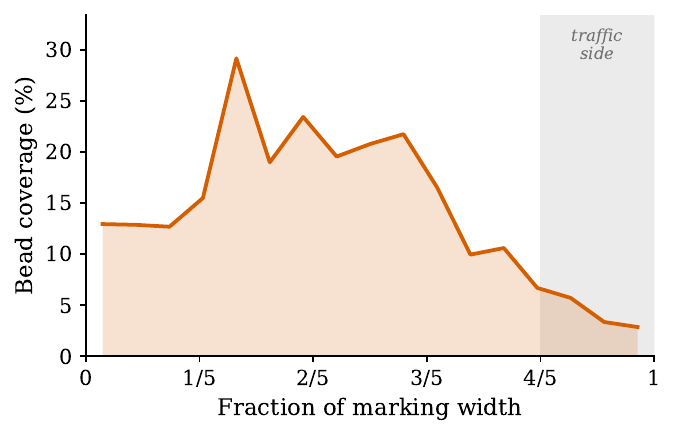}
\caption{Sandstone}
\end{subfigure}

\vspace{1pt}

\begin{subfigure}[b]{0.39\textwidth}
\includegraphics[width=\linewidth]{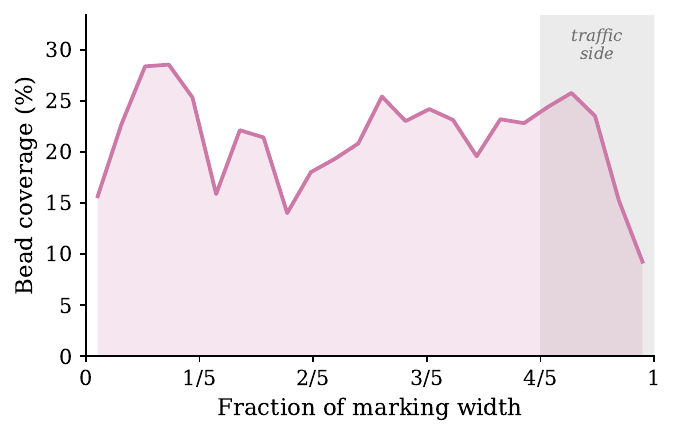}
\caption{Hibbing}
\end{subfigure}
\hfill
\begin{subfigure}[b]{0.39\textwidth}
\includegraphics[width=\linewidth]{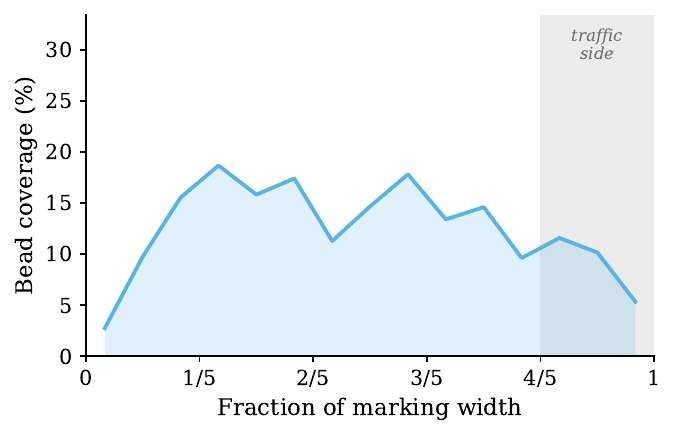}
\caption{Mountain Iron}
\end{subfigure}

\vspace{1pt}

\begin{subfigure}[b]{0.39\textwidth}
\includegraphics[width=0.85\linewidth]{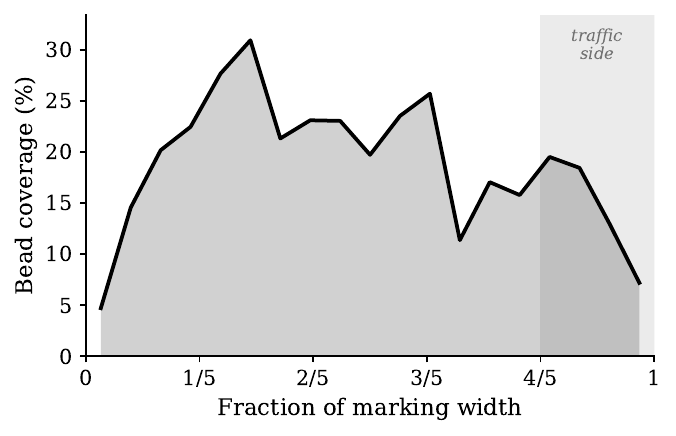}
\caption{Floodwood}
\end{subfigure}

\caption{Measured bead coverage across the marking width at the seven field sites. Image position is normalized by the number of images collected at each site.}
\label{fig:coverage_profiles_supp}
\end{figure*}

Figure~\ref{fig:coverage_profiles_supp} shows the complete transverse coverage profiles. Rochert, Sandstone, Moorhead, Mountain Iron, and Floodwood generally showed higher coverage near the center of the marking and lower coverage near the edges. The largest decrease often occurred along the traffic side of the marking. Mean coverage decreased from 23.5\% to 1.9\% at Rochert, from 21.8\% to 4.0\% at Sandstone, and from 21.8\% to 11.4\% at Moorhead. Mountain Iron decreased from 17.3\% to 9.0\%, while Floodwood decreased from 25.8\% to 14.5\%.

\begin{figure*}[!tbp]
\centering
\includegraphics[width=0.8\textwidth]{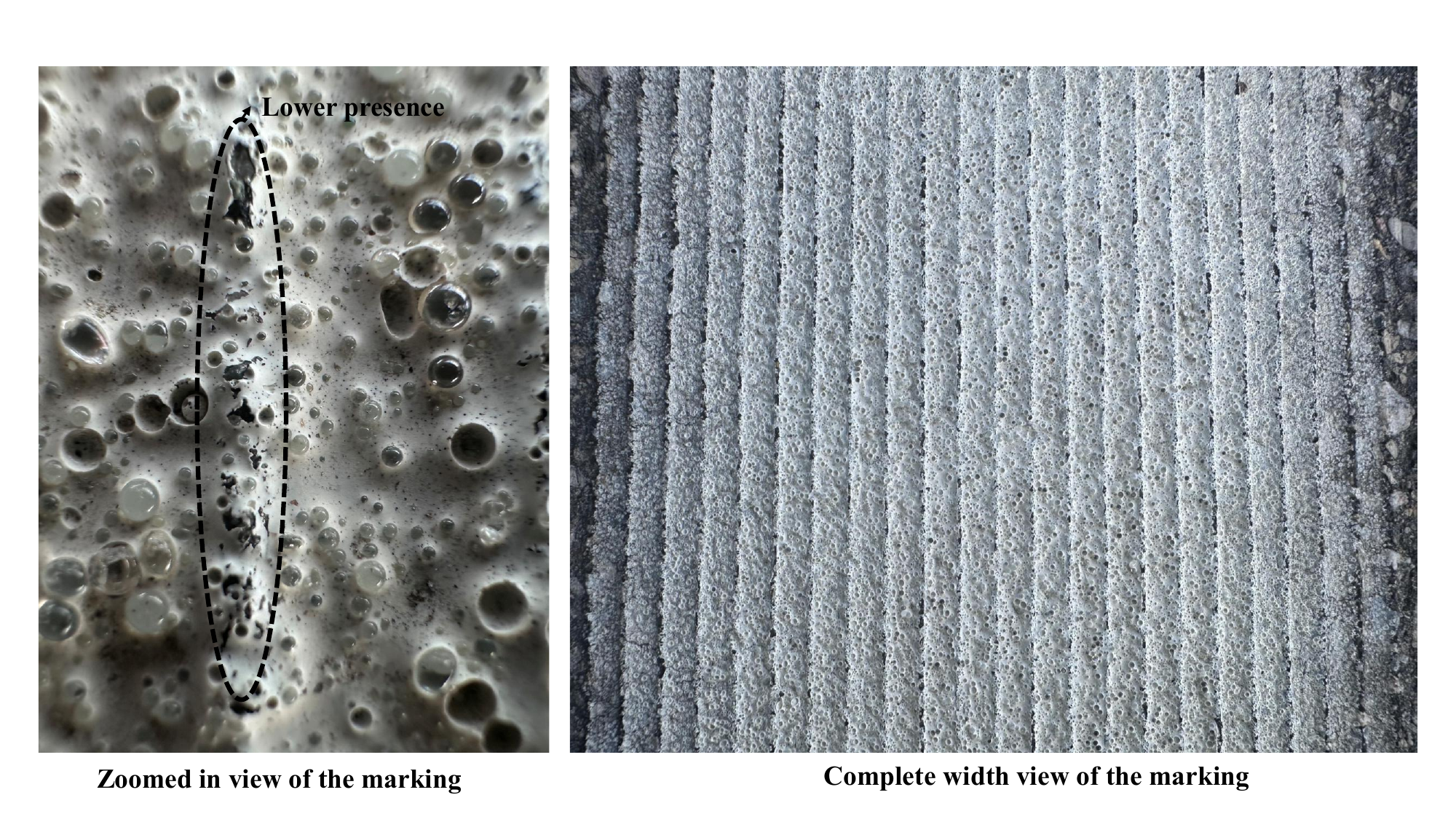}
\caption{Close range and full width views of the longitudinally grooved marking at Osage.}
\label{fig:osageview_supp}
\end{figure*}

Hibbing showed a more even distribution across the marking width. Osage had coverage below 5.6\% in every width region and showed a repeating pattern. The marking was installed within a longitudinally grooved recess, as shown in Fig.~\ref{fig:osageview_supp}. The transverse sequence crossed alternating ridge and trough regions. The alternating ridge and trough geometry may influence bead retention and explain the observed variations in coverage. This interpretation is observational because the field images were not independently annotated.

\subsection{Bead Loss During Laboratory Wear}
\label{sec:lab_wear_details}

The laboratory specimens provided a controlled application of the workflow to the same surfaces at known wear states. Two marking materials were evaluated. These were MFUA 10 traffic paint and waterborne latex traffic paint, both with drop on glass beads. The specimens were imaged at 0, 100, 1{,}100, and 3{,}000 tire loading cycles.

The images were processed using nonoverlapping $512\times512$ tiles, eight-way test time augmentation, and $\tau=0.625$. Bead coverage was calculated as the percentage of pixels classified as bead. Measured coverage decreased with increasing wear for both materials. The latex paint showed a faster decline during the early cycles, while MFUA 10 decreased more gradually. The fitted curves are descriptive summaries of four wear states, and are not intended as complete material performance models. Moreover, the laboratory wear images were not independently annotated. These measurements illustrate the monitoring of progressive wear rather than provide additional validation of segmentation accuracy.

\section{Deployment and Adaptation}
\label{sec:deployment}

This section provides additional implementation details for the two applications described below.

\subsection{Desktop Application}
\label{sec:desktop_app}

The workflow was implemented in desktop and Android applications under the BeadV name. The desktop application supports image review and runs an Open Neural Network Exchange (ONNX) version of U-Net with EfficientNet-B4 on the central processing unit (CPU), without requiring a graphics processing unit (GPU) or the training framework. Images are processed using nonoverlapping $512\times512$ tiles, ImageNet normalization, $\tau=0.625$, a 50-pixel minimum region area, and distance-transform watershed with $d=11$. Eight-pass test-time augmentation was used for the analyses reported in this paper but is disabled by default in the distributed application to improve interactive speed.

\begin{figure*}[!tbp]
\centering
\includegraphics[width=0.65\linewidth,height=0.56\textheight,keepaspectratio]{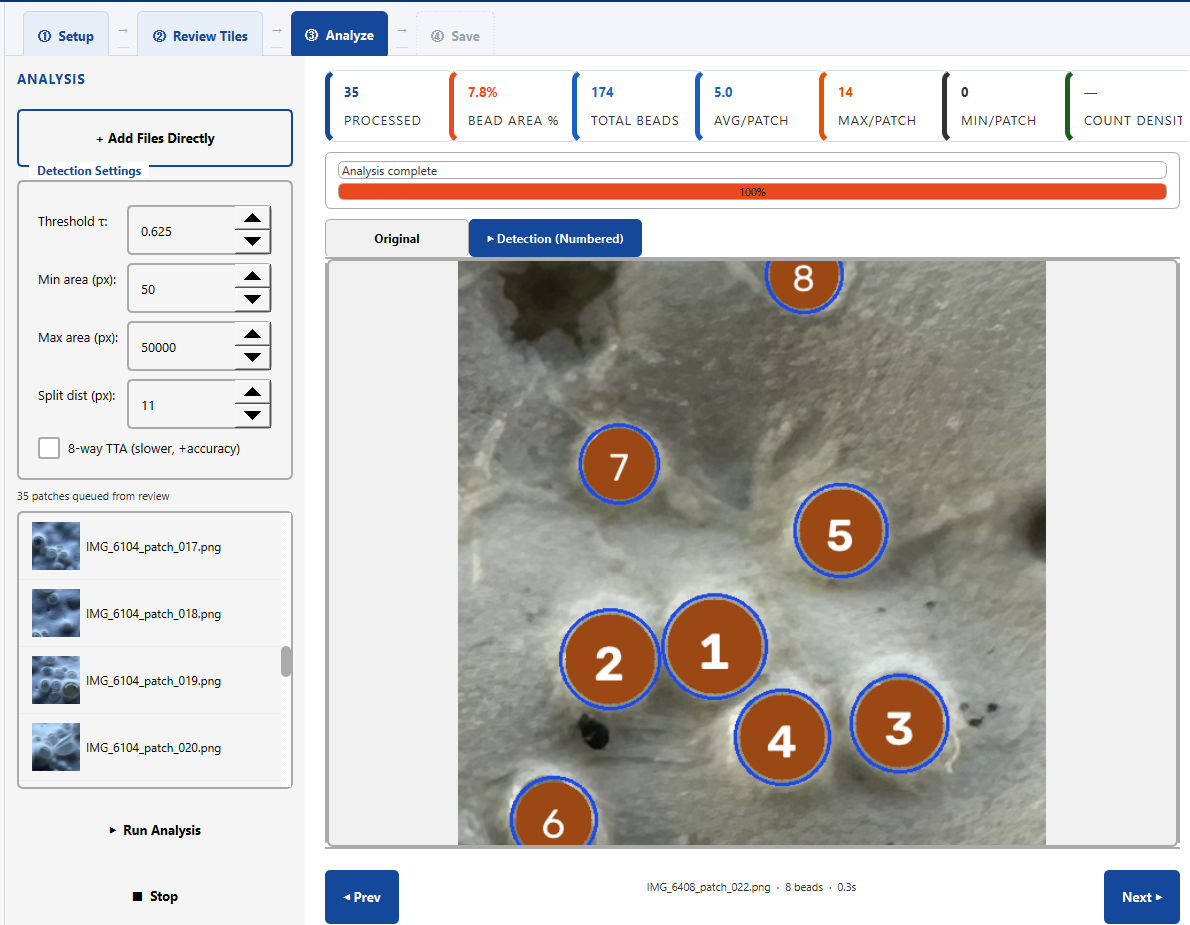}
\caption{The BeadV desktop application for pavement marking glass bead assessment.}
\label{fig:desktop_app}
\end{figure*}

The application organizes each inspection through a reading workflow. Images are divided into tiles, and users can include or exclude individual tiles before analysis. The results include bead counts, bead coverage, and numbered detection overlays, as shown in Figure~\ref{fig:desktop_app}. Readings are stored in projects within a local database. They can be exported as PDF reports or as CSV, GeoJSON, and KML files.

\subsection{Android Application}
\label{sec:android_app}

A native Android application was developed for image capture and on-site assessment using a lighter U-Net with a MobileNetV2 encoder. The trained checkpoint was converted from PyTorch to ONNX and then to TensorFlow Lite. At $\tau=0.625$, the ONNX and TensorFlow Lite outputs showed zero pixel disagreement and a Dice agreement of 1.000 for the tested images.

\begin{figure*}[!tbp]
\centering
\includegraphics[width=0.55\linewidth,height=0.53\textheight,keepaspectratio]{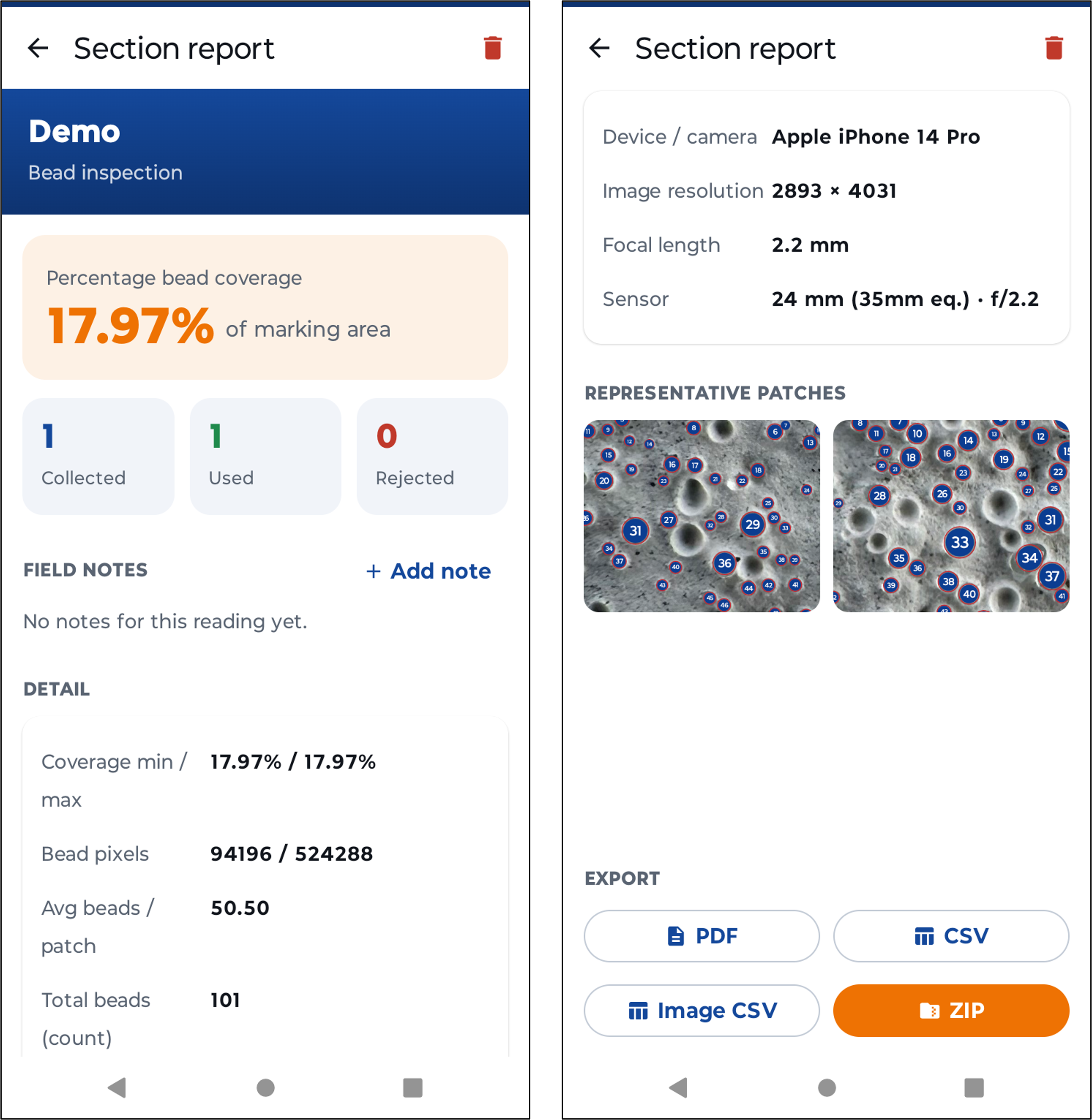}
\caption{Section report produced by the BeadV Android application.}
\label{fig:phone_app}
\end{figure*}

The resulting 25 MB model runs offline through the TensorFlow Lite interpreter. The application uses the same $512\times512$ image size, normalization, default threshold, and bead coverage definition as the desktop tool. Defocused images are screened using Laplacian variance before analysis. Unlike the desktop application, which uses distance-transform watershed, the Android application uses a simplified local maxima procedure for counting. Figure~\ref{fig:phone_app} shows the mobile report.

\section{Note on Training Dataset Size}

Table~\ref{tab:learning_curve} summarizes the effect of training set size and provides an estimate of the annotation effort that may be needed when adapting the workflow. Models were trained with 30, 50, 100, and 200 annotated patches using three seeds, while the validation and evaluation sets remained unchanged. With 200 training patches, mean evaluation Dice was $0.8735 \pm 0.0029$, compared with $0.8843$ for the full model trained with 691 patches. Watershed counting improved count MAE for models trained with 100 patches or more, but did not improve counting at 30 or 50 patches. At 200 patches, watershed count MAE was $2.30 \pm 0.18$ beads per patch, compared with $1.68$ for the full model. These results suggest that useful performance can be obtained with a few hundred annotated patches, although the amount of data needed will depend on the new marking and imaging conditions. 
These results also indicate that watershed requires a reasonably stable binary prediction before its splitting step becomes useful.

\begin{table*}[!tbp]
\centering
\caption{Effect of training set size on evaluation performance. Results for 30 to 200 training patches are the mean and standard deviation across seeds 17, 42, and 99. The result for 691 patches is from seed 17. Validation and evaluation sets were unchanged. The same operating threshold and watershed parameter $d=11$ were used for all models.}
\label{tab:learning_curve}
\small
\setlength{\tabcolsep}{4pt}
\renewcommand{\arraystretch}{1.05}
\begin{adjustbox}{max width=\linewidth}
\begin{tabular}{rrrrrr}
\toprule
$n_{\mathrm{train}}$ & Dice & IoU & MAE (CC) &
MAE (watershed) & $\Delta$ MAE
\tabularnewline
\midrule
30  & $0.8233{\pm}0.0063$ & $0.7094{\pm}0.0087$ &
$3.70{\pm}0.29$ & $3.98{\pm}0.19$ & $+0.28$
\tabularnewline
50  & $0.8371{\pm}0.0047$ & $0.7279{\pm}0.0075$ &
$3.30{\pm}0.12$ & $3.34{\pm}0.11$ & $+0.04$
\tabularnewline
100 & $0.8537{\pm}0.0081$ & $0.7524{\pm}0.0115$ &
$3.04{\pm}0.22$ & $\mathbf{2.61{\pm}0.11}$ &
$\mathbf{-0.43}$
\tabularnewline
200 & $0.8735{\pm}0.0029$ & $0.7822{\pm}0.0048$ &
$3.10{\pm}0.12$ & $\mathbf{2.30{\pm}0.18}$ &
$\mathbf{-0.80}$
\tabularnewline
691 & 0.8843 & 0.7985 & 2.85 & $\mathbf{1.68}$ &
$\mathbf{-1.17}$
\tabularnewline
\bottomrule
\end{tabular}
\end{adjustbox}
\end{table*}

\section{Conclusions}
\label{sec:conclusions}

This study developed and evaluated a deep learning-based workflow for quantifying visible glass bead coverage, count, and spatial distribution from close-range pavement marking images. The dataset comprised 1{,}181 annotated $512 \times 512$ patches containing 26{,}814 individually labeled beads from roadway, airfield, and laboratory markings. Parent-image-level partitioning prevented data leakage arising from patches of the same photograph. However, because all sites were represented in each partition and the evaluation set was used for comparative model analysis, the reported performance represents a within-study benchmark rather than independent validation on unseen sites.

Deep learning substantially outperformed six conventional image analysis methods, which struggled to distinguish beads from bright paint regions, surface texture, fractured beads, and reflections. Screening 21 encoder--decoder configurations revealed limited variation in segmentation accuracy. U-Net with EfficientNet-B4 was selected for its favorable balance between segmentation accuracy and model size, using 36\% fewer parameters than the highest-ranked configuration. With Dice loss, the model achieved a three-seed mean Dice of $0.884 \pm 0.001$. Using seed 17, test-time augmentation, and a validation-selected threshold of $\tau = 0.625$, it achieved evaluation Dice and IoU values of 0.884 and 0.799, respectively.

Connected-components counting yielded a mean absolute error (MAE) of 2.85 beads per patch and a mean error of $-1.75$, primarily because touching beads merged into single regions. Distance-transform watershed reduced MAE to 1.68 beads per patch (41\% reduction), increased count correlation to $r = 0.984$, and reduced systematic bias to a mean error of $+0.17$. This approach achieved count accuracy comparable to the larger end-to-end Mask2Former model (MAE of 1.59) without additional learned parameters, demonstrating the importance of explicit instance separation.

Training with 200 annotated patches achieved a mean Dice of 0.874, compared with 0.884 using 691 patches. Watershed improved counting with at least 100 training patches but not with 30 or 50. These findings suggest that adaptation may be feasible with a few hundred annotated patches, although annotation requirements depend on marking materials, imaging conditions, and surface characteristics.

Field applications at seven Minnesota sites revealed substantial transverse variation in bead coverage, with five sites exhibiting lower coverage near marking edges. Laboratory applications showed decreasing coverage over 3{,}000 tire-loading cycles, with distinct deterioration trajectories for MFUA and latex markings. These applications illustrate spatial assessment and repeated wear monitoring but lack independent annotations and do not establish the causes of field patterns or provide a comprehensive material performance comparison.

The workflow was implemented in offline desktop and Android applications. The CPU-based desktop application provides bead coverage, counts, visual overlays, project management, and data export. The Android application employs a lighter U-Net with MobileNetV2 for on-site assessment. Although model conversion preserved thresholded predictions on the tested images, the mobile model and counting procedure were not evaluated against the complete desktop workflow, precluding assumptions of equivalent accuracy.

Overall, the proposed framework connects bead-level segmentation with quantitative engineering measurements, supporting potential construction quality assessment and condition monitoring. Visible bead coverage, however, does not directly quantify retroreflectivity, which also depends on embedment, bead damage, contamination, and orientation. Future research should validate the workflow at the network level using site-independent datasets spanning diverse marking types, colors, locations, wear conditions, pavement surfaces, and lighting conditions. Concurrent measurements of bead coverage and retroreflectivity are needed to establish their relationship. Further studies should examine the effects of bead properties, marking texture, and durability.

\FloatBarrier\small\bibliographystyle{splncs04}
\bibliography{ascexmpl-new}
\end{document}